%% file: main.tex
\documentclass{article}

\PassOptionsToPackage{numbers,compress}{natbib}

\usepackage[main, final]{neurips_2026}

\usepackage[utf8]{inputenc}
\usepackage[T1]{fontenc}
\usepackage{hyperref}
\hypersetup{
    colorlinks=true,
    linkcolor=blue,
    citecolor=blue,
    urlcolor=blue,
    linktocpage=true,
    hypertexnames=false,
    breaklinks=true
}
\usepackage{url}
\usepackage{booktabs}
\usepackage{amsfonts}
\usepackage{nicefrac}
\usepackage{microtype}
\usepackage{xcolor}

\usepackage{enumitem}

\usepackage{caption}

\input{math_commands}

\usepackage[capitalize,noabbrev]{cleveref}

\title{A Theory of Adversary-Directed Online Learning}

\author{
    Steve Hanneke\\
    Department of Computer Science\\
    Purdue University\\
    West Lafayette, IN, USA\\
    \texttt{steve.hanneke@gmail.com}\\
    \And
    Amirreza Shaeiri\\
    Department of Computer Science\\
    Purdue University\\
    West Lafayette, IN, USA\\
    \texttt{amirreza.shaeiri@gmail.com}\\
}

\begin{document}

\maketitle

\begin{abstract}
    We introduce the problem of \emph{adversary-directed} online learning, in which the learner is aware of the set of instances in advance, and an adversary adaptively determines their ordering during the learning process. Surprisingly, this formulation has not been previously studied, perhaps due to its conceptual resemblance to the traditional adversarial online learning problem, despite related models, including the transductive, self-directed, and best-order, having been extensively explored. However, by utilizing novel techniques, we demonstrate that the landscape of adversary-directed online learning significantly diverges from that of traditional adversarial online learning. In the realizable setting, we establish a trichotomy of possible rates of the minimax number of mistakes. Specifically, for a learning horizon $\operatorname{T}$, the minimax number of mistakes can only be of the orders $\Theta(\operatorname{T})$, $\Theta(\log \operatorname{T})$, or $\Theta(1)$. To prove this, we introduce a new combinatorial complexity parameter, termed the perfect Littlestone dimension, whose finiteness distinguishes the $\Theta(\log \operatorname{T})$ rate from the $\Theta(\operatorname{T})$ rate. On the other hand, in the agnostic setting, we essentially show a dichotomy of possible rates of the minimax expected regret. In particular, if the learner plays for $\operatorname{T} \in \mathbb{N}$ rounds, its minimax expected regret can only be of the orders $\Theta(\operatorname{T})$, or $\widetilde{\Theta}(\sqrt{\operatorname{T}})$, which is also characterized by the finiteness of the perfect Littlestone dimension. Technically, a key ingredient in the proof of our $\mathcal{O}(\log \operatorname{T})$ and $\widetilde{\mathcal{O}}(\sqrt{\operatorname{T}})$ upper bounds is a novel online learning algorithm that leverages a new notion of shattering based on the perfect Littlestone dimension, which exploits the adaptive adversarial nature of the problem.
\end{abstract}

\input{Main/Introduction}

\input{Main/RelatedWork}

\input{Main/Preliminaries}

\input{Main/Realizable}

\input{Main/Conclusion}

\input{Main/Acknowledgments}

\clearpage

\bibliographystyle{plainnat}
\bibliography{References}
\clearpage

\appendix
\input{Appendix/Deferred}

\input{Appendix/Agnostic}

\input{Appendix/Relationships}

\clearpage

\input{checklist}

\end{document}

%% file: math_commands.tex
\usepackage{amsmath}
\usepackage{amssymb}
\usepackage{mathtools}
\usepackage{amsthm}
\usepackage{thmtools}
\usepackage{etoolbox}

\usepackage{amsfonts}
\usepackage{mathrsfs}
\usepackage{dsfont}
\usepackage{bm}

\usepackage{relsize}
\usepackage{nicefrac}
\usepackage{centernot}

\usepackage{accents}

\theoremstyle{plain}
\newtheorem{theorem}{Theorem}[section]
\newtheorem{lemma}[theorem]{Lemma}
\newtheorem{proposition}[theorem]{Proposition}

\theoremstyle{definition}
\newtheorem{definition}[theorem]{Definition}

\theoremstyle{remark}
\newtheorem{remark}[theorem]{Remark}

\newtheorem{localclaim}{Claim}
\AtBeginEnvironment{proof}{\setcounter{localclaim}{0}}

\makeatletter
\newenvironment{localproof}[1][Proof]
{\par\normalfont\topsep6pt plus6pt\trivlist \item[\hskip\labelsep\itshape #1\@addpunct{.}]}
{\endtrivlist\@endpefalse}
\makeatother

\newcommand{\widebar}[1]{\accentset{\rule{0.9em}{0.75pt}}{#1}}

\DeclareMathOperator*{\argmax}{arg\,max}
\DeclareMathOperator*{\argmin}{arg\,min}

\usepackage{tcolorbox}
\tcbset{
    rounded corners,
    colback = white,
    before skip = 0.25cm,
    after skip = 0.5cm,
    boxrule = 2pt,
    arc = 10pt
}



%% file: Main/Introduction.tex
\section{Introduction} \label{Introduction}

Online learning is a fundamental topic that dates back to early work by \cite{robbins1952sequential, blackwell1956approachability, hannan1957approximation, rosenblatt1958perceptron}. In the computer science community, this research direction gained prominence with the seminal paper by \cite{littlestone1988learning}, which introduced the problem of online binary classification for general concept classes. In this problem, during each round, an adversary first selects an instance from the instance space (e.g., a space of images). Subsequently, the learner predicts a binary label from the label space (e.g., two image categories). Once the prediction is made, the adversary reveals its chosen label. Moreover, the primary goal is to minimize the number of incorrect predictions over time.

\paragraph{A Theoretical Gap.} In contrast to the above formulation of online learning, an alternative setup involves scenarios where the set of instances is predetermined before the start of the game. A few models within this setup have been extensively studied in both the statistical and computational learning communities. These studies notably include the self-directed model \cite{DBLP:journals/siamcomp/GoldmanRS93, DBLP:journals/ml/GoldmanS94, DBLP:conf/colt/Ben-DavidEK95, DBLP:journals/ml/Ben-DavidE98, DBLP:conf/alt/DevulapalliH24, Diakonikolas2023SelfDirectedLC, kontonis2024gain, sokolov2024self}, in which the \textit{learner} adaptively determines the order of instances \textit{during the learning process}, the best-order model \cite{ben1997online}, which allows the \textit{learner} to select the order of instances \textit{at the beginning of the game}, and the worst-order or transductive model \cite{ben1997online, hanneke2024trichotomy, hanneke2024multiclass, hanneke2025a, chaseoptimal, raman2025transductivelearningaugmentedonlineregression}, which allows the \textit{adversary} to select the order of instances \textit{at the beginning of the game}. In particular, these variants provide differing levels of learner control over instance selection. This raises the following natural theoretical question:

\begin{center}
\textit{What happens in the adversary-directed model, in which the \textbf{adversary} adaptively determines the order of instances \textbf{during the learning process}?}
\end{center}

\begin{table}[!t]
\centering
\renewcommand{\arraystretch}{1.25}
\setlength{\tabcolsep}{8pt}
\begin{tabular}{|c|c|c|}
\hline
\textbf{Model} & \textbf{Who chooses the order?} & \textbf{When is it chosen?} \\
\hline
Self-directed & Learner & Adaptive during the game \\
\hline
Best-order & Learner & At the beginning of the game \\
\hline
Worst-order / Transductive & Adversary & At the beginning of the game \\
\hline
\textbf{Adversary-directed} & \textbf{Adversary} & \textbf{Adaptive during the game} \\
\hline
\end{tabular}
\vspace{0.5em}
\caption{Comparison of models within the setup where the set of instances is predetermined before the start of the game. The last row corresponds to the adversary-directed model studied in this work.}
\vspace{-2em}
\label{tab: model-comparison}
\end{table}

Surprisingly, this specific model has not previously been studied, possibly because of its conceptual resemblance to the traditional adversarial online learning problem. However, by leveraging novel techniques, we demonstrate that the landscape of adversary-directed online learning differs substantially from that of traditional adversarial online learning. In addition, as our second main technical contribution, we establish a quantitative separation between the adversary-directed model and the worst-order model, which is the most closely related model.

\paragraph{A Real-World Example.} Consider a scenario in which an outbreak of an unknown virus occurs in a few cities, infecting the entire population of those cities, whose total size is $\operatorname{T} \in \mathbb{N}$. The goal is to develop a decision-making system that recommends effective medications to infected individuals under minimal assumptions. For simplicity, suppose that each patient responds positively to exactly one of the two drugs $A$ or $B$. At each time step, a new patient from the remaining untreated individuals requires a recommendation. Following each prediction, we receive feedback that indicates whether the chosen drug was effective for that patient.

In the above example, it is not natural to assume that, before the process begins, a fixed order on the $\operatorname{T}$ patients is known, specifying when each patient will present for treatment. This makes the \textit{transductive} model unsuitable and, consequently, also rules out the \textit{best-order} and \textit{self-directed} models. On the other hand, only assuming that patients arrive from a much larger global population may unnecessarily result in substantially more prediction mistakes that are unavoidable in this model. Indeed, our theoretical results show that there exist favorable concept classes, including linear separators, for which any learner can be forced to incur a number of mistakes linear in $\operatorname{T}$ in the \textit{adversarial online} model, whereas in the \textit{adversary-directed} model there exists a learner that always incurs at most logarithmically many mistakes in $\operatorname{T}$ while still preserving the adversary’s adaptivity.

The order in which patients arrive can also depend on the past. All infected individuals will eventually receive treatment, and a positive outcome for one patient may encourage another patient, for example a friend, to seek treatment sooner. Therefore, adaptive ordering is meaningful here. We view the adaptive adversary as a conceptual worst-case model, not as a claim that the order is literally chosen adversarially in every round.

\subsection{Overview of the Main Results} \label{Intro: Overview of the Main Results}

In the subsequent subsection, we provide an overview of the primary results of our paper, along with a summary of the proof techniques.

\subsubsection{Adversary-Directed Online Learning Framework} \label{Intro: Adversary-Directed Online Learning Framework}

We consider a sequential game between the learner and an adversary over a total of $\operatorname{T} \in \mathbb{N}$ rounds. Initially, an adversary selects a set $\mathrm{S}$ of size $\operatorname{T}$ of instances, all belonging to a known non-empty instance space $\mathcal{X}$, and reveals it to the learner. Set $\mathbf{S} = \mathrm{S}$. Moreover, in each round $t \in \{1, 2, \ldots, \operatorname{T}\}$: First, the adversary chooses an instance $x_t$ from $\mathbf{S}$ and updates $\mathbf{S}$ as $\mathbf{S} \setminus \{x_t\}$. Then, the adversary chooses a label $y_t$ from a known non-empty label space $\mathcal{Y}$, which can potentially be infinite. Following this, the learner predicts a label $\hat{y}_t$ from $\mathcal{Y}$, which can possibly be randomized (we only assume standard measure-theoretic properties). Lastly, the adversary reveals $y_t$ to the learner. Before proceeding, following well-established frameworks in learning theory, we consider a concept class $\mathcal{C}$ to be the set of mappings from $\mathcal{X}$ to $\mathcal{Y}$ known to the learner before the game begins. For additional details, see \autoref{Adversary-Directed Online Learning Framework}.

\subsubsection{Realizable Setting} \label{Intro: Realizable Setting}

In the realizable setting, we assume that the sequence $(x_1, y_1), \ldots, (x_{\operatorname{T}}, y_{\operatorname{T}})$, played by the adversary, is consistent with a concept within the concept class $\mathcal{C}$. Moreover, in this setting, the learner’s objective is to achieve a low value of the standard notion of the total number of mistakes over $\operatorname{T}$ rounds. In particular, we aim to establish upper and lower bounds on the best achievable worst-case total number of mistakes, as a function of the concept class $\mathcal{C}$ and the time horizon $\operatorname{T}$, which we denote by $\mathbf{M}^{\star}(\mathcal{C}, \operatorname{T})$. For additional details, see \autoref{Realizable Setting Definitions}.

We begin by recalling the definition of the Littlestone dimension from \cite{littlestone1988learning, ben2009agnostic, daniely2011multiclass}. A shattered Littlestone tree by $\mathcal{C}$ is a finite rooted perfect binary tree in which each non-leaf node is labeled by an instance from $\mathcal{X}$, and the two outgoing edges of each non-leaf node are labeled by distinct labels from $\mathcal{Y}$, with the property that for every root-to-leaf path there exists a concept $c \in \mathcal{C}$ consistent with that path. The Littlestone dimension of a concept class $\mathcal{C}$, denoted by $\operatorname{LD}(\mathcal{C})$, is the supremum $d$ for which there exists a Littlestone tree of depth $d$ shattered by $\mathcal{C}$. This dimension provides a characterization of learnability in the adversarial online learning model.

\paragraph{A New Combinatorial Complexity Parameter.} The perfect Littlestone dimension of a concept class $\mathcal{C}$, denoted by $\operatorname{PLD}(\mathcal{C})$, is the supremum $d$ for which there exists a Littlestone tree of depth $d$ shattered by $\mathcal{C}$, whose nodes are labeled by a finite subset of $\mathcal{X}$ of size at most $d$. For additional details, see \autoref{Combinatorial Complexity Parameters}.

Our primary result in this part demonstrates that for a learning horizon $\operatorname{T} \in \mathbb{N}$, the minimax number of mistakes can only be of the orders $\Theta(\operatorname{T})$, $\Theta(\log \operatorname{T})$, or $\Theta(1)$. Furthermore, this trichotomy is fully characterized by the finiteness of the Littlestone dimension and the perfect Littlestone dimension. Formally, we have the following theorem.

\begin{theorem} \label{introduction_theorem_1}
Let $\mathcal{C} \subseteq \mathcal{Y}^{\mathcal{X}}$ be a concept class such that $|\mathcal{C}| \geq 2$. Then, the following holds.
\begin{align*}
    \mathbf{M}^{\star}(\mathcal{C}, \operatorname{T}) \in
    \begin{cases}
        \Theta(1), & \operatorname{LD}(\mathcal{C}) < \infty, \\[4pt]
        \Theta(\log \operatorname{T}), & \operatorname{LD}(\mathcal{C}) = \infty \; \text{and} \; \operatorname{PLD}(\mathcal{C}) < \infty, \\[4pt]
        \Theta(\operatorname{T}), & \operatorname{PLD}(\mathcal{C}) = \infty.
    \end{cases}
\end{align*}
Here and throughout, the asymptotic notation is with respect to $\operatorname{T} \to \infty$.
\end{theorem}

\textbf{Technical Innovation.} The proof of the above theorem consists of several components. Here, we focus on the upper bound in the $\log \operatorname{T}$ regime, which requires novel techniques. A natural idea is to employ the Halving algorithm, with experts corresponding to the concepts in $\mathcal{C}$, whose number of distinct labelings induced on $\mathrm{S}$ is bounded via the Sauer-Shelah-Perles (SSP) Lemma. Although this approach is effective in the binary setting, it fails to yield meaningful guarantees in the multiclass setting with an infinite label space, since the number of distinct labelings induced on $\mathrm{S}$ may be infinite. To overcome this obstacle, we first introduce a new notion of shattering tailored to this problem. Specifically, we say that a finite set of instances is shattered if it can witness a perfect Littlestone dimension equal to its cardinality. Now, under the assumption that $\operatorname{PLD}(\mathcal{C}) < \infty$, the number of shattered subsets of $\mathrm{S}$ is at most $\sum_{i=0}^{\operatorname{PLD}(\mathcal{C})} \binom{\operatorname{T}}{i} \leq (\operatorname{T} + 1)^{\operatorname{PLD}(\mathcal{C})}$. Moreover, a key observation is that once no such shattered subsets of positive size remain, the learner can make no further mistakes. Our algorithm, called Max-Shatter, guarantees that each mistake reduces the number of shattered subsets by at least a factor of two. Consequently, the total number of mistakes is bounded by $\mathcal{O}(\log \operatorname{T})$. In essence, the crucial idea is to replace the standard Halving algorithm’s potential—namely, the number of consistent concepts—with a new potential defined as the number of shattered subsets, leveraging the perfect Littlestone dimension. For additional details, see \autoref{Realizable Setting}.

\subsubsection{Agnostic Setting} \label{Intro: Agnostic Setting}

In the agnostic setting, we make no assumptions about the sequence $(x_1, y_1), (x_2, y_2), \ldots, (x_{\operatorname{T}}, y_{\operatorname{T}})$, played by the adversary. Moreover, in this setting, the learner’s objective is to achieve a low value of the standard notion of expected regret over $\operatorname{T}$ rounds. This notion compares the expected number of mistakes made by the learner to that of the best concept in the class $\mathcal{C}$ on the sequence played by the adversary. In particular, we aim to establish upper and lower bounds on the best achievable worst-case expected regret, as a function of the concept class $\mathcal{C}$ and the time horizon $\operatorname{T}$, which we denote by $\mathbf{R}^{\star}(\mathcal{C}, \operatorname{T})$. For additional details, see \autoref{Agnostic Setting Definitions}.

Our primary result in this part demonstrates that for a learning horizon $\operatorname{T} \in \mathbb{N}$, the minimax expected regret can only be of the orders $\widetilde{\Theta}(\sqrt{\operatorname{T}})$, or $\Theta(\operatorname{T})$. Furthermore, this almost dichotomy is characterized by the finiteness of the perfect Littlestone dimension. Formally, we have the following theorem.

\begin{theorem} \label{introduction_theorem_2}
Let $\mathcal{C} \subseteq \mathcal{Y}^{\mathcal{X}}$ be a concept class such that $|\mathcal{C}| \geq 2$. Then, the following holds.
\begin{align*}
    \mathbf{R}^{\star}(\mathcal{C}, \operatorname{T}) \in
    \begin{cases}
        \widetilde{\Theta}(\sqrt{\operatorname{T}}), & \operatorname{PLD}(\mathcal{C}) < \infty, \\[4pt]
        \Theta(\operatorname{T}), & \operatorname{PLD}(\mathcal{C}) = \infty.
	\end{cases}
\end{align*}
\end{theorem}

\textbf{Techniques.} The proof of the above theorem involves a few pieces. Here, we focus on the upper bound in the $\widetilde{\Theta}(\sqrt{\operatorname{T}})$ regime. Similarly to the realizable case, a natural idea is to employ the Multiplicative Weights algorithm, with experts corresponding to the concepts in $\mathcal{C}$, whose number of distinct labelings induced on $\mathrm{S}$ is bounded via the Sauer-Shelah-Perles (SSP) Lemma. While this approach is effective in the binary setting, it again fails to yield meaningful guarantees in the multiclass setting with an infinite label space, since the number of distinct labelings induced on $\mathrm{S}$ may be infinite. To overcome this obstacle, we rely on the dynamic experts technique of \cite{ben2009agnostic} combined with the hallucinated labels technique of the recent work of \cite{hanneke2023multiclass}. In particular, dynamic experts are constructed based on the algorithm that achieves the upper bound in the $\Theta(\log \operatorname{T})$ regime in the realizable setting. For additional details, see \autoref{Agnostic Setting}.

\subsubsection{On The Perfect Littlestone Dimension} \label{Intro: On The Perfect Littlestone Dimension}

In the binary classification setting, the perfect Littlestone dimension coincides with the $\operatorname{VC}$ dimension; hence, PAC learnability implies adversary-directed online learnability in this setting. Moreover, this implies that many natural concept classes, including thresholds over $\mathbb{R}$, axis-aligned rectangles, linear separators over $\mathbb{R}^d$ for $d \in \mathbb{N}$, and neural networks, are learnable in the adversary-directed online model, but not in the adversarial online model, in which learnability is equivalent to having finite Littlestone dimension.

In contrast, in multiclass classification with an infinite label space setting, the perfect Littlestone dimension can be arbitrarily larger than the $\operatorname{DS}$ dimension; so, multiclass PAC learnability does not imply multiclass adversary-directed online learnability. Note that multiclass PAC learnability is characterized by the $\operatorname{DS}$ dimension \cite{brukhim2022characterization, daniely2014optimal}. Formally, we have the following proposition.

\begin{proposition} \label{introdunction_proposition_1}
There exists a concept class $\mathcal{C} \subseteq \mathcal{Y}^{\mathcal{X}}$ such that $\operatorname{PLD}(\mathcal{C}) = \infty$ and $\operatorname{DS}(\mathcal{C}) = 1$, where $\operatorname{DS}(\mathcal{C})$ denotes the $\operatorname{DS}$ dimension of $\mathcal{C}$, which is formally defined in \autoref{More on Combinatorial Complexity Parameters}.
\end{proposition}

Next, the model most closely related to the adversary-directed model is the worst-order, or transductive, model. In this model, roughly speaking, the adversary is restricted to selecting the order of instances at the beginning of the game. Moreover, informally, the Level-constrained Littlestone dimension characterizes learnability in this model in both the realizable and the agnostic settings. In light of this, we complete our results by providing quantitative upper and lower bounds on the Level-constrained Littlestone dimension in terms of the perfect Littlestone dimension. Formally, we have the following theorem.

\begin{theorem} \label{introdunction_theorem_3}
Let $\mathcal{C} \subseteq \mathcal{Y}^{\mathcal{X}}$ be a concept class. If $2 \leq \operatorname{PLD}(\mathcal{C}) < \infty$, then we have:
\begin{equation*}
    \Bigg \lfloor \sqrt{\frac{2 (\operatorname{PLD}(\mathcal{C}) - 1)}{\log ( \operatorname{PLD}(\mathcal{C}) ) }} \Bigg \rfloor \leq \operatorname{LLD}(\mathcal{C}) \leq \operatorname{PLD}(\mathcal{C}),
\end{equation*}
where $\operatorname{LLD}(\mathcal{C})$ is the Level-constrained Littlestone dimension of $\mathcal{C}$, which is formally defined in \autoref{More on Combinatorial Complexity Parameters}. Moreover, if $\operatorname{PLD}(\mathcal{C}) = \infty$, then $\operatorname{LLD}(\mathcal{C}) = \infty$.
\end{theorem}

\textbf{Techniques.} The above theorem constitutes the second novel contribution of this manuscript. The right inequality follows directly from the definitions, whereas the proof of the left inequality is more involved and has a tree Ramsey flavor. Specifically, we begin by considering a witnessing tree for the perfect Littlestone dimension. We then apply a bottom-up combinatorial argument, based on the pigeonhole principle, to construct a new tree that witnesses the Level-constrained Littlestone dimension. For additional details, see \autoref{Relationships}.

\textbf{Quantitative Separation.} The right inequality can be strict: for every $m \in \mathbb{N}$, there is a class with $\operatorname{PLD} = 3m$ and $\operatorname{LLD} = 2m$. Moreover, for the classes of \cite{chaseoptimal} with Littlestone dimension $d$, at horizon $2^d - 1$, the adversary can force $d$ mistakes in our model, but at most $\mathcal{O}(\sqrt{d})$ in the worst-order model (see \autoref{Relationships}).

\begin{remark}
Ignoring quantitative aspects, it is natural to conjecture that the trichotomy can be proved directly using the level-constrained Littlestone dimension, rather than the perfect Littlestone dimension. However, we are not aware of any such direct proof.
\end{remark}

\subsection{Organization} \label{Intro: Organization}

The remainder of the paper is organized as follows. In \autoref{Related Work}, we discuss a wider range of related works. In \autoref{Notations, Definitions, and Preliminaries}, we formally set the notation and definitions. Subsequently, in \autoref{Realizable Setting} and \autoref{Deferred Proofs of The Realizable Setting}, we present our results for the realizable setting. Then, in \autoref{Agnostic Setting}, we extend our results to the agnostic setting. Afterward, in \autoref{Relationships}, we provide results that illustrate the relationship between the perfect Littlestone dimension and other related combinatorial complexity parameters. Eventually, in \autoref{Conclusion, Discussion, and Future Directions}, we conclude the manuscript and outline future directions.


%% file: Main/RelatedWork.tex
\section{Related Work} \label{Related Work}

\paragraph{Online Learning.} For traditional adversarial online learning in the binary classification setting, Littlestone established that the Littlestone dimension exactly characterizes the minimax total number of mistakes in the realizable setting \cite{littlestone1988learning}. Building on this, the work of \cite{ben2009agnostic} demonstrated that the Littlestone dimension continues to characterize the learnability within the agnostic setting. Since these contributions, online learning has been extensively studied across a range of settings, including multiclass \cite{daniely2011multiclass, hanneke2023multiclass}, bandit feedback \cite{daniely2011multiclass, daniely2013price, long2017new, geneson2021note, raman2023multiclass, 10.5555/3737916.3742034, hanneke2024for, hanneke2025nonuniform}, real-valued regression \cite{abernethy2008optimal, rakhlin2010online, rakhlin2014online, rakhlin2015online, rakhlin2015sequential, rakhlin2017empirical, daskalakis2022fast, attias2023optimal, raman2024online}, and some others. In addition, online learning is connected to an extensive list of topics, such as universal learning \cite{bousquet2021theory}, differential privacy \cite{alon2019private, bun2020equivalence, alon2022private}, and learning in games \cite{rakhlin2013optimization, syrgkanis2015fast, daskalakis2022fast}. Furthermore, given its foundational nature, it is not surprising that online learning has numerous practical applications.

\paragraph{Multiclass Learning.} A significant body of theoretical research, motivated by practical applications, has focused on multiclass learning, including the work of \cite{natarajan1988two, natarajan1989learning, ben1992characterizations, haussler1995generalization, rubinstein2006shifting, daniely2011multiclass, daniely2012multiclass, daniely2014optimal, brukhim2021multiclass}. Despite these efforts, a combinatorial characterization of multiclass learning with possibly an unbounded number of classes within Valiant’s PAC learning framework remained an open problem until recently. This gap was resolved by the seminal work of \cite{brukhim2022characterization}, which established that the combinatorial complexity parameter proposed by \cite{daniely2014optimal}, termed the $\operatorname{DS}$ dimension, characterizes learnability in both realizable and agnostic settings \cite{david2016supervised, cohen2025samplecomplexityagnosticmulticlass}. Notably, key motivations for studying the multiclass setting with an infinite label space include obtaining guarantees that are independent of the number of labels and gaining theoretical insights from the analysis of infinite limits. Moreover, this setting is particularly relevant to applied machine learning tasks, such as face recognition and next-word prediction, which often involve extremely large label spaces.

%% file: Main/Preliminaries.tex
\section{Notations, Definitions, and Preliminaries} \label{Notations, Definitions, and Preliminaries}

In this section, we first set our basic notation in \autoref{Basic Notations}. Then, we present the adversary-directed online learning framework in \autoref{Adversary-Directed Online Learning Framework}. Finally, we define the main combinatorial complexity parameters in this paper in \autoref{Combinatorial Complexity Parameters}.

\subsection{Notations} \label{Basic Notations}

In this subsection, we present the basic notation used throughout the paper. Let $\mathbb{N}$ and $\mathbb{R}$ stand for the set of natural numbers and real numbers, respectively. We denote by $\overline{\mathbb{N}}$ the extended natural number system defined as $\overline{\mathbb{N}} := \mathbb{N} \cup \{ +\infty \}$. In addition, for a given $n \in \mathbb{N}$, we use $[n]$ to denote $\big \{ 1, 2, \ldots, n \big \}$. Next, for a given set $I \subseteq \mathbb{N}$, a sequence indexed by $I$ is a function with domain $I$. Let $\mathrm{X}$ be a sequence indexed by a set $I \subseteq \mathbb{N}$. For any $i \in I$, we write $\mathrm{X}[i]$ to denote $\mathrm{X}(i)$. Now, suppose that for each $i \in I$, $\mathrm{X}_i$ is itself a sequence indexed by a set $J_i \subseteq \mathbb{N}$. Then, for any $i \in I$ and $j \in J_i$, we write $\mathrm{X}[i, j]$ to denote $(\mathrm{X}_i)_j = \big(\mathrm{X}(i)\big)(j)$. Afterward, we denote by $A \times B$ the Cartesian product of two arbitrary sets $A$ and $B$. In addition, for any set $A$ and any $n \in \mathbb{N}$, we let $A^n$ indicate $n$ times the Cartesian product of $A$ with itself. Note that for any set $A$, we define $A^0 := \{\emptyset\}$. Also, given a set $A$, we denote by $A^{*}$ the set of all finite sequences of members of $A$; more formally, $A^{*} := \bigcup^{\infty}_{T = 0} A^T$. Then, for arbitrary sets $X$ and $Y$, we use $Y^X$ to denote the space of all functions from $X$ to $Y$. Going further, let $e$ and $\log{(\cdot)}$ stand for Euler's number and the Logarithm function in the base $2$, respectively. Moreover, for $\mathcal{C} \subseteq \mathcal{Y}^{\mathcal{X}}$ and $\mathcal{X}^{\prime} \subseteq \mathcal{X}$, we write $\mathcal{C} \restriction_{\mathcal{X}^{\prime}} := \{ c|_{\mathcal{X}^{\prime}} \mid c \in \mathcal{C} \}$, where $c|_{\mathcal{X}^{\prime}}$ is the restriction of $c$ to $\mathcal{X}^{\prime}$. Finally, we use $\mathcal{O}(\cdot)$, $\Omega(\cdot)$, and $\Theta(\cdot)$ to denote the standard asymptotic notation in theoretical computer science. Furthermore, we use $\widetilde{\mathcal{O}}(\cdot)$ and $\widetilde{\Theta}(\cdot)$ to hide poly-logarithmic factors.

\subsection{Adversary-Directed Online Learning Framework} \label{Adversary-Directed Online Learning Framework}

In this subsection, we present the adversary-directed online learning framework. To do so, first, we give the problem setup in \autoref{Problem Setup}. Then, we formulate the problem in \autoref{Game}. Afterward, we define the algorithms in \autoref{Rules}. Finally, we provide the associated definitions with the realizable and agnostic settings in \autoref{Realizable Setting Definitions} and \autoref{Agnostic Setting Definitions}, accordingly.

\subsubsection{Problem Setup} \label{Problem Setup}

Fix a non-empty set $\mathcal{X}$ as the instance space. Also, fix a non-empty set $\mathcal{Y}$ equipped with a $\sigma$-algebra $\sigma(\mathcal{Y})$ such that for every $y \in \mathcal{Y}$ the singleton set $\{y\}$ is measurable as the label space. We note briefly that for deterministic algorithms, no measurability assumption on $\mathcal{Y}$ is required. Following well-established frameworks in learning theory, let $\mathcal{C} \subseteq \mathcal{Y}^\mathcal{X}$ be the concept class. For simplicity, we specify instances of the adversary-directed online learning framework solely based on the concept class $\mathcal{C}$, which is defined relative to $\mathcal{X}$ and the measurable structure $(\mathcal{Y}, \sigma(\mathcal{Y}))$.

\subsubsection{Game} \label{Game}

Let $\operatorname{T} \in \mathbb{N}$. The problem of adversary-directed online learning is formulated as a $\operatorname{T}$-round sequential game between a learner and an adversary. Initially, an adversary selects a sequence $\mathrm{S}$ of size $\operatorname{T}$ of instances, namely $\mathrm{S} \in \mathcal{X}^{\operatorname{T}}$, and reveals it to the learner. Set $\mathbf{S} = [\operatorname{T}]$. Moreover, on each round $t \in [\operatorname{T}]$:

\begin{enumerate}
    \item The adversary chooses an index $i_t$ from $\mathbf{S}$ corresponding to $x_t = \mathrm{S}[i_t]$ and updates $\mathbf{S} = \mathbf{S} \setminus \{i_t\}$.
    \item The adversary chooses a label $y_t$ from $\mathcal{Y}$.
    \item The learner predicts a label $\hat{y}_t$ from $\mathcal{Y}$.
    \item The adversary reveals $y_t$ to the learner.
\end{enumerate}

\subsubsection{Rules} \label{Rules}

We consider two types of adversary-directed online learning rules: deterministic and randomized.

A deterministic adversary-directed online learning rule is a function that maps a finite sequence of instances, a valid finite sequence of index-label pairs received so far, and an index, to a label. To be completely formal, we provide the following definition.

\begin{definition} [Deterministic Rule] \label{def: deterministic-rule}
Let $\mathcal{D} = \big \{ (\mathrm{X}, \mathrm{I}, \mathrm{Y}) \; \big | \; \mathrm{X} \in \mathcal{X}^{*}, \: \mathrm{I} \in [|\mathrm{X}|]^{*}, \: \mathrm{Y} \in \mathcal{Y}^{*}, \: |\mathrm{I}| \leq |\mathrm{X}|, \: \forall_{i \in [|\mathrm{I}|]} \; \forall_{j \in [|\mathrm{I}|], \, i \neq j} \; \mathrm{I}[i] \neq \mathrm{I}[j], \: |\mathrm{Y}| = |\mathrm{I}| - 1 \big \}$. A deterministic adversary-directed online learning rule is a mapping $\mathbf{A}: \mathcal{D} \rightarrow \mathcal{Y}$.
\end{definition}

Fix a deterministic adversary-directed online learning rule $\mathbf{A}$. Also, fix $\operatorname{T} \in \mathbb{N}$. Let $\mathcal{S}$ be a finite sequence of instance-label pairs of size $\operatorname{T}$, that is, $\mathcal{S} \in (\mathcal{X} \times \mathcal{Y})^{\operatorname{T}}$. We denote by $\mathbf{A}(\mathcal{S}) \in \mathcal{Y}^{\operatorname{T}}$ the sequence of outputs of $\mathbf{A}$ when the adversary's choices are obtained according to $\mathcal{S}$. Here and throughout, before the game begins, the learner receives the instances of $\mathcal{S}$ in an order that depends only on their multiset, and not on their order in $\mathcal{S}$.

Next, a randomized adversary-directed online learning rule is a function that maps a finite sequence of instances, a valid finite sequence of index-label pairs received so far, and an index, to a probability measure over $(\mathcal{Y}, \sigma(\mathcal{Y}))$ for predicting the next label; we denote the set of such measures by $\Pi(\mathcal{Y})$. To be completely formal, we provide the following definition.

\begin{definition} [Randomized Rule] \label{def: randomized-rule}
Let $\mathcal{D} = \big \{ (\mathrm{X}, \mathrm{I}, \mathrm{Y}) \; \big | \; \mathrm{X} \in \mathcal{X}^{*}, \: \mathrm{I} \in [|\mathrm{X}|]^{*}, \: \mathrm{Y} \in \mathcal{Y}^{*}, \: |\mathrm{I}| \leq |\mathrm{X}|, \: \forall_{i \in [|\mathrm{I}|]} \; \forall_{j \in [|\mathrm{I}|], \, i \neq j} \; \mathrm{I}[i] \neq \mathrm{I}[j], \: |\mathrm{Y}| = |\mathrm{I}| - 1 \big \}$. A randomized adversary-directed online learning rule is a mapping $\mathbf{A}: \mathcal{D} \rightarrow \Pi(\mathcal{Y})$.
\end{definition}

Fix a randomized adversary-directed online learning rule $\mathbf{A}$. Also, fix $\operatorname{T} \in \mathbb{N}$. Let $\mathcal{S}$ be a finite sequence of instance-label pairs of size $\operatorname{T}$, that is, $\mathcal{S} \in (\mathcal{X} \times \mathcal{Y})^{\operatorname{T}}$. We denote by $\mathbf{A}(\mathcal{S}) \in \Pi(\mathcal{Y})^{\operatorname{T}}$ the random sequence of outputs of $\mathbf{A}$ when the adversary's choices are obtained according to $\mathcal{S}$. Moreover, we can view a single sample of $\mathbf{A}(\mathcal{S})$ as $\mathbf{A}^{\prime}(\mathcal{S})$ for a deterministic adversary-directed online learning rule $\mathbf{A}^{\prime}$.

\subsubsection{Realizable Setting} \label{Realizable Setting Definitions}

We start by defining a realizable sequence. Next, to assess the performance of deterministic algorithms in the realizable setting, we adapt the well-established notion of the total number of mistakes to our framework. Finally, we define the best achievable worst-case total number of mistakes in our framework.

\begin{definition}[Realizable Sequence] \label{def: realizable-sequence}
Fix $\operatorname{T} \in \mathbb{N}$. Let $\mathcal{S}$ be a sequence of size $\operatorname{T}$ of instance-label pairs, namely $\mathcal{S} \in (\mathcal{X} \times \mathcal{Y})^{\operatorname{T}}$. We say that $\mathcal{S}$ is realizable by a concept class $\mathcal{C}$ if there exists a concept $c \in \mathcal{C}$ such that for every $t \in [\operatorname{T}]$, we have $c(\mathcal{S}[t, 1]) = \mathcal{S}[t, 2]$.
\end{definition}

\begin{definition}[Number of Mistakes] \label{def: number-of-mistakes}
Let $\mathbf{A}$ be a deterministic adversary-directed online learning rule. Fix $\operatorname{T} \in \mathbb{N}$. Let $\mathcal{S}$ be a finite sequence of instance-label pairs of size $\operatorname{T}$, namely $\mathcal{S} \in (\mathcal{X} \times \mathcal{Y})^{\operatorname{T}}$. We define the total number of mistakes made by $\mathbf{A}$ on the sequence $\mathcal{S}$, denoted by $\mathbf{M}(\mathbf{A}; \mathcal{S})$, as follows:
\begin{equation*}
    \mathbf{M}(\mathbf{A}; \mathcal{S}) := \mathlarger{\sum_{t = 1}^{\operatorname{T}}} \; \mathlarger{\mathds{1}} \Big \{ \mathbf{A}(\mathcal{S})[t] \neq \mathcal{S}[t, 2] \Big \}.
\end{equation*}
\end{definition}

\begin{definition}[Optimal Mistake Bound] \label{def: optimal-mistake-bound}
The best achievable worst-case total number of mistakes as a function of the concept class $\mathcal{C}$ and the time horizon $\operatorname{T}$, denoted by $\mathbf{M}^{\star}(\mathcal{C}, \operatorname{T})$, is defined as follows:
\begin{equation*}
    \mathbf{M}^{\star}(\mathcal{C}, \operatorname{T}) := \inf_{\mathbf{A} \, \in \, \mathcal{A}} \;\; \sup_{\substack{\mathcal{S} \, \in \, (\mathcal{X} \times \mathcal{Y})^{\operatorname{T}} \; \text{realizable by} \; \mathcal{C}}} \; \mathbf{M}(\mathbf{A}; \mathcal{S}),
\end{equation*}
where $\mathcal{A}$ is the set of all deterministic adversary-directed online learning rules.
\end{definition}

\paragraph{Deterministic vs.\ Randomized Rules.} In the realizable setting, we restrict attention to deterministic rules for simplicity. However, our lower bound arguments in this setting extend, up to universal constant factors, to randomized rules, even against oblivious adversaries.

\vspace{-0.5\baselineskip}

\paragraph{Oblivious vs.\ Adaptive Adversaries.} Although the above definition is stated for an oblivious adversary, all of our results extend to adaptive adversaries. In particular, in the realizable setting with deterministic rules, the two frameworks coincide.

\subsubsection{Agnostic Setting} \label{Agnostic Setting Definitions}

To assess the performance of randomized algorithms in the agnostic setting, we adapt the well-established game-theoretic notion of expected regret to our framework. Finally, we define the best achievable worst-case expected regret in our framework.

\begin{definition}[Expected Number of Mistakes] \label{def: expected-number-of-mistakes}
Let $\mathbf{A}$ be a randomized adversary-directed online learning rule. Fix $\operatorname{T} \in \mathbb{N}$. Let $\mathcal{S}$ be a finite sequence of instance-label pairs of size $\operatorname{T}$, namely $\mathcal{S} \in (\mathcal{X} \times \mathcal{Y})^{\operatorname{T}}$. We define the expected total number of mistakes made by $\mathbf{A}$ on the sequence $\mathcal{S}$, denoted by $\widebar{\mathbf{M}}(\mathbf{A}; \mathcal{S})$, as follows:
\begin{equation*}
    \widebar{\mathbf{M}}(\mathbf{A}; \mathcal{S}) := \mathbb{E}_{\mathbf{A}^{\prime}(\mathcal{S}) \sim \mathbf{A}(\mathcal{S})} \; \big [ \mathbf{M}(\mathbf{A}^{\prime}; \mathcal{S}) \big ].
\end{equation*}
\end{definition}

\begin{definition}[Expected Regret] \label{def: expected-regret}
Let $\mathbf{A}$ be a randomized adversary-directed online learning rule. Fix $\operatorname{T} \in \mathbb{N}$. Let $\mathcal{S}$ be a finite sequence of instance-label pairs of size $\operatorname{T}$, namely $\mathcal{S} \in (\mathcal{X} \times \mathcal{Y})^{\operatorname{T}}$. We define the expected regret of $\mathbf{A}$ on the sequence $\mathcal{S}$ against the performance of the concept class $\mathcal{C}$, denoted by $\mathbf{R}(\mathbf{A}; \mathcal{S}; \mathcal{C})$, as follows:
\begin{equation*}
    \mathbf{R}(\mathbf{A}; \mathcal{S}; \mathcal{C}) := \widebar{\mathbf{M}}(\mathbf{A}; \mathcal{S}) - \inf_{c \in \mathcal{C}} \; \sum_{t = 1}^{\operatorname{T}} \; \mathds{1} \big \{ c(\mathcal{S}[t, 1]) \neq \mathcal{S}[t, 2] \big \}.
\end{equation*}
\end{definition}

\begin{definition}[Optimal Expected Regret] \label{def: optimal-expected-regret}
The best achievable worst-case expected regret as a function of the concept class $\mathcal{C}$ and the time horizon $\operatorname{T}$, denoted by $\mathbf{R}^{\star}(\mathcal{C}, \operatorname{T})$, is defined as follows:
\begin{equation*}
    \mathbf{R}^{\star}(\mathcal{C}, \operatorname{T}) := \inf_{\mathbf{A} \, \in \, \mathcal{A}} \;\; \sup_{\mathcal{S} \, \in \, (\mathcal{X} \times \mathcal{Y})^{\operatorname{T}}} \; \mathbf{R}(\mathbf{A}; \mathcal{S}; \mathcal{C}),
\end{equation*}
where $\mathcal{A}$ is the set of all randomized adversary-directed online learning rules.
\end{definition}

\paragraph{Deterministic vs.\ Randomized Rules.} In the agnostic setting, whenever $|\mathcal{C}| \ge 2$, it is not hard to see that every deterministic rule has worst-case expected regret at least $\operatorname{T}/2$.

\vspace{-0.5\baselineskip}

\paragraph{Oblivious vs.\ Adaptive Adversaries.} Although the above definition is stated for an oblivious adversary, all of our results extend to adaptive adversaries. In particular, in the agnostic setting, we rely on Lemma~4.1 of \cite{cesa2006prediction}.

\subsection{Combinatorial Complexity Parameters} \label{Combinatorial Complexity Parameters}

In this subsection, we define the main combinatorial complexity parameters in this paper. 

\begin{definition}[Finite Rooted Perfect Binary Tree] \label{def: finite_rooted_perfect_binary_tree}
A finite rooted perfect binary tree is a rooted tree with a finite number of nodes in which each non-leaf node has exactly two children and all leaves have the same depth.
\end{definition}

\begin{definition}[Littlestone Tree] \label{def: littlestone-tree}
Let $\mathcal{C} \subseteq \mathcal{Y}^{\mathcal{X}}$ be a concept class. A Littlestone tree for $\mathcal{C}$ is a finite rooted perfect binary tree in which each non-leaf node is labeled by an instance from $\mathcal{X}$, and the two outgoing edges of each non-leaf node are labeled by distinct labels from $\mathcal{Y}$.
\end{definition}

\begin{definition}[Shattered Littlestone Tree] \label{def: shattered-littlestone-tree}
Let $\mathcal{C} \subseteq \mathcal{Y}^{\mathcal{X}}$ be a concept class, and let $\mathcal{T}$ be a Littlestone tree for $\mathcal{C}$. We say that $\mathcal{T}$ is shattered by $\mathcal{C}$ if for every root-to-leaf path in $\mathcal{T}$, identified by $\mathfrak{p} \in (\mathcal{X} \times \mathcal{Y})^{*}$, there exists a concept $c \in \mathcal{C}$ such that for every $i \in [|\mathfrak{p}|]$, we have: $c(\mathfrak{p}[i, 1]) = \mathfrak{p}[i, 2]$.
\end{definition}

\begin{definition}[Littlestone dimension] \label{def: ld}
Let $\mathcal{C} \subseteq \mathcal{Y}^{\mathcal{X}}$ be a concept class. The Littlestone dimension of $\mathcal{C}$, denoted by $\operatorname{LD}(\mathcal{C}) \in \overline{\mathbb{N}} \cup \{0\}$, is defined as a $\sup_{d \in \mathbb{N} \cup \{0\}}$ such that there exists a Littlestone tree of depth $d$ for $\mathcal{C}$, which is shattered by $\mathcal{C}$. Also, if $\mathcal{C} = \emptyset$, we have: $\operatorname{LD}(\mathcal{C}) = 0$.
\end{definition}

\begin{definition}[Perfect Littlestone dimension] \label{def: pld}
Let $\mathcal{C}\subseteq \mathcal{Y}^{\mathcal{X}}$ be a concept class. The perfect Littlestone dimension of $\mathcal{C}$, denoted by $\operatorname{PLD}(\mathcal{C}) \in \overline{\mathbb{N}} \cup \{0\}$, is defined as follows:
\begin{align*}
  \operatorname{PLD}(\mathcal{C}) := \sup \, \Bigl\{ \, d \in \mathbb{N} \cup \{0\} \mid \exists \, \mathcal{X}^{\prime} \subseteq \mathcal{X} \; \text{with} \; |\mathcal{X}'| = d \; \text{such that} \; \operatorname{LD}(\mathcal{C}\restriction_{\mathcal{X}^{\prime}}) \geq d \, \Bigr\}.
\end{align*}
\end{definition}

Finally, we briefly note that the last four definitions remain well-defined even when $\mathcal{X} = \emptyset$.


%% file: Main/Realizable.tex
\section{Realizable Setting} \label{Realizable Setting}

In this section, as our most technically novel contribution, we demonstrate that a Logarithmic upper bound on the minimax total number of mistakes becomes achievable, assuming the finiteness of the perfect Littlestone dimension. Formally, we have the following lemma.

\begin{lemma}[The finiteness of the $\operatorname{PLD}$ implies $\mathcal{O}(\log\operatorname{T})$] \label{lemma: logT-upper-bound}
Let $\mathcal{C} \subseteq \mathcal{Y}^{\mathcal{X}}$ be a concept class. Moreover, suppose that $\operatorname{PLD}(\mathcal{C}) < \infty$. Then, we have:
\begin{equation*}
    \mathbf{M}^{\star}(\mathcal{C}, \operatorname{T}) \in \mathcal{O} \Bigl( \operatorname{PLD}(\mathcal{C}) \, \log \big( \operatorname{T} / \max\{1, \operatorname{PLD}(\mathcal{C})\} \big) \Bigr).
\end{equation*}
\end{lemma}

\begin{proof}
We begin by presenting the following three definitions. For every $\mathcal{V} \subseteq \mathcal{Y}^{\mathcal{X}}$, every $x \in \mathcal{X}$, and every $y \in \mathcal{Y}$, define $\mathcal{V}^{ \, x \to y}$ as follows: $\mathcal{V}^{ \, x \to y} := \bigl \{ c \mid c \in \mathcal{V}, \, c(x) = y \bigr \}$. In addition, given a finite set $\mathrm{S} \subseteq \mathcal{X}$ of size $n$ for some $n \in \mathbb{N} \cup \{0\}$ and $\mathcal{V} \subseteq \mathcal{Y}^{\mathcal{X}}$, we say that $\mathrm{S}$ is perfectly shattered by $\mathcal{V}$, if $\operatorname{PLD}(\mathcal{V} \restriction_{\mathrm{S}}) = n$ and $\mathcal{V} \neq \emptyset$. Finally, for a given finite set $\mathrm{S} \subseteq \mathcal{X}$ of size $n$ for some $n \in \mathbb{N} \cup \{0\}$ and $\mathcal{V} \subseteq \mathcal{Y}^{\mathcal{X}}$, define $\operatorname{Sh} \big ( \mathrm{S}, \mathcal{V} \big )$ to be the set of all subsets of $\mathrm{S}$ that are perfectly shattered by $\mathcal{V}$.

Using the last two definitions above, we now present the following claim.\\

\begin{localclaim} \label{clm: shatter-count}
Let $\mathrm{S} \subseteq \mathcal{X}$ with $|\mathrm{S}| = n$ for some $n \in \mathbb{N}$, and let $\mathcal{V} \subseteq \mathcal{Y}^{\mathcal{X}}$. Then, we have:
\begin{equation*}
    \bigl| \operatorname{Sh} \big ( \mathrm{S}, \mathcal{V} \big ) \bigr| \leq \mathlarger{\sum_{i = 0}^{d}} \binom{n}{i} \leq \left( \frac{e \, n}{\max\{1, \min\{n, d\}\}} \right)^{d},
\end{equation*}
where $d = \operatorname{PLD}(\mathcal{V})$.
\end{localclaim}

\begin{localproof}
The second inequality is standard (e.g., by applying Stirling's approximation), so we focus on the first. Assume by contradiction that $\big| \operatorname{Sh} \big ( \mathrm{S}, \mathcal{V} \big ) \big| > \sum_{i = 0}^{d} \binom{n}{i}$. Then, there exists a set $\mathrm{S}^{\prime} \subseteq \mathrm{S}$ with $|\mathrm{S}^{\prime}| \geq d+1$ that is perfectly shattered by $\mathcal{V}$. By the definition of perfect shattering, this implies $\operatorname{PLD}(\mathcal{V} \restriction_{\mathrm{S}^{\prime}}) = |\mathrm{S}^{\prime}| \geq d + 1$.  Now, just recall \autoref{def: pld}: $\operatorname{PLD}(\mathcal{V}) := \sup \Bigl\{ d \in \mathbb{N} \cup \{0\} \mid \exists \, \mathcal{X}^{\prime} \subseteq \mathcal{X} \; \text{with} \; |\mathcal{X}'| = d \; \text{such that} \; \operatorname{LD}(\mathcal{V}\restriction_{\mathcal{X}^{\prime}}) \geq d \Bigr\}$. In particular, it implies $\operatorname{PLD}(\mathcal{V}) \geq \operatorname{PLD}(\mathcal{V} \restriction_{\mathrm{S}^{\prime}})$. Thus, we have: $\operatorname{PLD}(\mathcal{V}) \geq \operatorname{PLD}(\mathcal{V}) + 1$. This shows a contradiction and completes the proof of the claim.
\end{localproof}

\begin{figure}[!t]
\renewcommand{\figurename}{Algorithm}
\captionsetup{skip=-5pt}
\centering
\begin{tcolorbox}

\begin{center}
\textbf{Max-Shatter Rule}
\end{center}

\noindent \textbf{Input:} A concept class $\mathcal{C} \subseteq \mathcal{Y}^{\mathcal{X}}$, a time horizon $\operatorname{T} \in \mathbb{N}$, and a sequence $\mathrm{S} \in \mathcal{X}^{\operatorname{T}}$.\\

\noindent \textbf{Initialize:} $\mathcal{V}_{0} = \mathcal{C}$, and $\mathbf{S}_{0} = \{ \mathrm{S}[i] \mid i \in [\operatorname{T}] \}$.\\

\noindent \textbf{For} $t = 1, 2, \ldots, \operatorname{T}$:
\begin{enumerate}
    \item Receive $x_t$.
    \item Predict $\hat{y}_t \in \argmax_{y \in \mathcal{Y}} \: \bigl| \operatorname{Sh} \bigl( \mathbf{S}_{t-1} \setminus \{x_t\}, \, \mathcal{V}^{\, x_t \to y}_{t - 1} \bigr) \bigr|$.
    \item Receive $y_t$.
    \item If $\hat{y}_t \neq y_t$, then update $\mathbf{S}_{t} = \mathbf{S}_{t - 1} \setminus \{x_t\}$ and $\mathcal{V}_{t} = \mathcal{V}^{\, x_t \to y_t}_{t - 1}$; otherwise, set $\mathbf{S}_{t} = \mathbf{S}_{t-1}$ and $\mathcal{V}_{t} = \mathcal{V}_{t-1}$.
\end{enumerate}
\end{tcolorbox}
\caption{The Max-Shatter rule. See all relevant definitions in the first paragraph of the proof of Lemma~\ref{lemma: logT-upper-bound}.}
\label{alg: max-shatter}
\end{figure}

We now proceed with the proof. Without loss of generality, we restrict our attention to the case where the sequence $\mathrm{S}$ selected by the adversary before the game begins has a length of at least $\operatorname{PLD}(\mathcal{C})$. Fix $\operatorname{T} \in \mathbb{N}$ and such a sequence $\mathrm{S} \in \mathcal{X}^{\operatorname{T}}$. Suppose that Algorithm~\ref{alg: max-shatter} makes a mistake in some round $t \in [\operatorname{T}]$. Then, $\mathbf{S}_t = \mathbf{S}_{t-1} \setminus \{x_t\}$, and moreover, $x_t \in \mathbf{S}_{t-1}$. Indeed, otherwise, $x_t$ was removed in an earlier mistake round, after which all concepts in $\mathcal{V}_{t-1}$ have the same label at $x_t$, which equals $y_t$ by realizability; thus, $\mathcal{V}_{t-1}^{\, x_t \to y} = \emptyset$ for every $y \neq y_t$, and hence $\hat{y}_t = y_t$, which is a contradiction. Define $\mathcal{A}_t := \operatorname{Sh}(\mathbf{S}_t, \mathcal{V}_{t-1}^{\, x_t \to \hat{y}_t})$, and $\mathcal{B}_t := \operatorname{Sh}(\mathbf{S}_t, \mathcal{V}_{t-1}^{\, x_t \to y_t})$. First, by the choice of $\hat{y}_t \in \argmax_{y \in \mathcal{Y}} \: \bigl| \operatorname{Sh} \bigl( \mathbf{S}_{t}, \, \mathcal{V}^{\, x_t \to y}_{t - 1} \bigr) \bigr|$, we have: $|\mathcal{B}_t| \leq |\mathcal{A}_t|$. Second, the key observation is that if $\mathbf{S}^{\prime} \in \mathcal{A}_t \cap \mathcal{B}_t$, then $\mathbf{S}^{\prime} \cup \{x_t\} \in \operatorname{Sh}(\mathbf{S}_{t-1}, \mathcal{V}_{t-1})$. Indeed, since $\mathbf{S}^{\prime} \in \mathcal{A}_t$, the set $\mathbf{S}^{\prime}$ is perfectly shattered by $\mathcal{V}_{t-1}^{\, x_t \to \hat{y}_t}$; similarly, since $\mathbf{S}^{\prime} \in \mathcal{B}_t$, it is perfectly shattered by $\mathcal{V}_{t-1}^{\, x_t\to y_t}$. As $\hat{y}_t \neq y_t$ on a mistake round, these two restrictions provide two distinct labels at $x_t$, and hence $\mathbf{S}^{\prime} \cup \, \{x_t\}$ is perfectly shattered by $\mathcal{V}_{t-1}$.

Let $\mathcal{F}_t := \operatorname{Sh}(\mathbf{S}_{t-1}, \mathcal{V}_{t-1})$. We have $\mathcal{A}_t \cup \mathcal{B}_t \subseteq \mathcal{F}_t$, since $\mathbf{S}_t \subseteq \mathbf{S}_{t-1}$ and restricting the concept class cannot create new perfectly shattered subsets. Moreover, by the key observation above, for every $\mathbf{S}^{\prime} \in \mathcal{A}_t \cap \mathcal{B}_t$, we have $\mathbf{S}^{\prime} \cup \{x_t\} \in \mathcal{F}_t$. Define $\mathcal{L}_t := \bigl\{ \mathbf{S}^{\prime} \cup \{x_t\} \mid \mathbf{S}^{\prime} \in \mathcal{A}_t \cap \mathcal{B}_t \bigr\}$. Now, the map $\mathbf{S}^{\prime} \mapsto \mathbf{S}^{\prime} \cup \{x_t\}$ is injective, and hence $|\mathcal{L}_t| = |\mathcal{A}_t \cap \mathcal{B}_t|$. Furthermore, $\mathcal{L}_t \cap (\mathcal{A}_t \cup \mathcal{B}_t) = \emptyset$, since every member of $\mathcal{A}_t \cup \mathcal{B}_t$ is a subset of $\mathbf{S}_t$, whereas every member of $\mathcal{L}_t$ contains $x_t \notin \mathbf{S}_t$. Therefore, we obtain:
\begin{align*}
    |\mathcal{F}_t| \geq |\mathcal{A}_t \cup \mathcal{B}_t| + |\mathcal{L}_t| = |\mathcal{A}_t \cup \mathcal{B}_t| + |\mathcal{A}_t \cap \mathcal{B}_t| = |\mathcal{A}_t| + |\mathcal{B}_t|.
\end{align*}
Recall that $|\mathcal{A}_t| \geq |\mathcal{B}_t|$ by the definition of the prediction $\hat{y}_t$, and hence $|\mathcal{F}_t| \geq 2 \, |\mathcal{B}_t|$. Next, on a mistake round, $\mathcal{V}_t = \mathcal{V}_{t-1}^{\, x_t \to y_t}$, and therefore $\operatorname{Sh}(\mathbf{S}_t, \mathcal{V}_t) = \mathcal{B}_t$. Consequently,
\begin{align*}
    |\operatorname{Sh} \bigl( \mathbf{S}_{t}, \, \mathcal{V}_{t} \bigr)| \leq \frac{1}{2} \, |\operatorname{Sh} \bigl( \mathbf{S}_{t-1}, \, \mathcal{V}_{t-1} \bigr)|.
\end{align*}

Now, since $|\mathbf{S}_{0}| \leq \operatorname{T}$ and $\operatorname{T} \geq \operatorname{PLD}(\mathcal{C})$, Claim~\ref{clm: shatter-count} yields $|\operatorname{Sh}(\mathbf{S}_{0}, \mathcal{V}_{0})| \leq \left( e \, \operatorname{T} / \max\{1, \operatorname{PLD}(\mathcal{C})\} \right)^{\operatorname{PLD}(\mathcal{C})}$. Since the adversary is realizable, for every $t \in [\operatorname{T}] \cup \{0\}$, we have: $\mathcal{V}_t \neq \emptyset$, which means $| \operatorname{Sh}(\mathbf{S}_t, \mathcal{V}_t)| \geq 1$ as $\emptyset$ is perfectly shattered by any nonempty class.

Consequently, since $\mathbf{S}_t$ and $\mathcal{V}_t$ do not change in rounds without a mistake, Algorithm~\ref{alg: max-shatter}, Max-Shatter Rule, can make at most $\log_2 \big |\operatorname{Sh} \, (\mathbf{S}_0,\mathcal{V}_0) \big| \leq \operatorname{PLD}(\mathcal{C}) \, \log_2 \big( e \, \operatorname{T} / \max\{1, \operatorname{PLD}(\mathcal{C})\} \big)$ mistakes over the $\operatorname{T}$ rounds. Equivalently, we have: $\mathbf{M}^{\star}(\mathcal{C}, \operatorname{T}) \leq \operatorname{PLD}(\mathcal{C}) \, \log \big ( e \, \operatorname{T} / \max\{1, \operatorname{PLD}(\mathcal{C})\} \big )$. Finally, as this holds for every $\operatorname{T} \geq \operatorname{PLD}(\mathcal{C})$, it follows that $\mathbf{M}^{\star}(\mathcal{C},\operatorname{T}) \in \mathcal{O} \big ( \operatorname{PLD}(\mathcal{C}) \, \log (\operatorname{T} / \max\{1, \operatorname{PLD}(\mathcal{C})\} ) \big )$. This finishes the proof.
\end{proof}

We conclude with the following proposition on the tightness of Lemma~\ref{lemma: logT-upper-bound}; its proof appears in \autoref{Deferred Proofs of The Realizable Setting}.

\begin{proposition} \label{proposition: tightness}
For every $d \in \mathbb{N}$, there exists a concept class $\mathcal{C} \subseteq \{-1, 1\}^\mathcal{X}$ with $\operatorname{PLD}(\mathcal{C}) = \operatorname{VC}(\mathcal{C}) = d$ such that $\mathbf{M}^{\star}(\mathcal{C},\operatorname{T}) \geq c \, d \log (\operatorname{T} / d)$ for every $\operatorname{T} \geq d$, where $c > 0$ is a universal constant.
\end{proposition}

%% file: Main/Conclusion.tex
\section{Conclusion, Discussion, and Future Directions} \label{Conclusion, Discussion, and Future Directions}

In this paper, we introduce the fundamental problem of adversary-directed online learning, in which the learner knows the adversarially chosen set of instances in advance, and an adversary adaptively determines the order in which instances are revealed, with the learner making a prediction upon each revelation. In the realizable setting, we establish a trichotomy of possible rates of the minimax number of mistakes. This shows that the landscape of adversary-directed online learning differs substantially from that of traditional adversarial online learning. On the other hand, in the agnostic setting, we essentially prove a dichotomy of possible rates of the minimax expected regret. In the course of our analysis, we introduce a new combinatorial complexity parameter, termed the perfect Littlestone dimension. On the technical side, our $\mathcal{O}(\log \operatorname{T})$ upper bound is achieved via a novel online learning algorithm, which utilizes a newly proposed shattering notion based on the perfect Littlestone dimension.

Our results characterize the possible rates as functions of $\operatorname{T}$ rather than exact class-dependent values of $\mathbf{M}^{\star}(\mathcal{C}, \operatorname{T})$, such as the constant in front of $\log \operatorname{T}$ in the logarithmic regime. We expect that a rank-type parameter, combined with an argument in the style of the Standard Optimal Algorithm of \cite{littlestone1988learning}, would capture these values. However, such parameters can be hard to calculate even for simple classes. Our characterization instead relies on the Littlestone dimension and the perfect Littlestone dimension, which is a simple modification of the Littlestone dimension and coincides with the $\operatorname{VC}$ dimension in the binary setting. Thus, we trade sharp class-dependent values for a more interpretable theory. A similar tradeoff appears in PAC learning, where the edge density of the one-inclusion graph can give sharper bounds than the $\operatorname{VC}$ dimension but is often much harder to calculate \cite{daniely2014optimal}.

Finally, we outline some avenues for future research arising from our study. In particular, it remains open how to address related frameworks, including (1) adversary-directed online learning under bandit feedback, (2) list adversary-directed online learning, and (3) adversary-directed online real-valued regression.

%% file: Main/Acknowledgments.tex
\acksection

Steve Hanneke acknowledges support by grant no.\ 2024243 from the United States - Israel Binational Science Foundation (BSF).

%% file: Appendix/Deferred.tex
\section{Deferred Proofs of The Realizable Setting} \label{Deferred Proofs of The Realizable Setting}

First, we restate the main theorem in the realizable setting for simplicity, and then we provide its proof.

\begin{theorem} \label{theorem_1}
Let $\mathcal{C} \subseteq \mathcal{Y}^{\mathcal{X}}$ be a concept class such that $|\mathcal{C}| \geq 2$. Then, the following holds.
\begin{align*}
    \mathbf{M}^{\star}(\mathcal{C}, \operatorname{T}) \in
    \begin{cases}
        \Theta(1), & \operatorname{LD}(\mathcal{C}) < \infty, \\[4pt]
        \Theta(\log \operatorname{T}), & \operatorname{LD}(\mathcal{C}) = \infty \; \text{and} \; \operatorname{PLD}(\mathcal{C}) < \infty, \\[4pt]
        \Theta(\operatorname{T}), & \operatorname{PLD}(\mathcal{C}) = \infty.
    \end{cases}
\end{align*}
\end{theorem}

\begin{proof}
We start with the first item. (1) First, we claim that for every $\operatorname{T} \in \mathbb{N}$, we have: $\mathbf{M}^{\star}(\mathcal{C}, \operatorname{T}) \geq 1$. To see this, we show that for every $\operatorname{T} \in \mathbb{N}$ and every deterministic adversary-directed online learning rule $\mathbf{A}$, there exists a sequence $\mathcal{S} \in (\mathcal{X} \times \mathcal{Y})^{\operatorname{T}}$ realizable by $\mathcal{C}$, such that $\mathbf{M}(\mathbf{A}; \mathcal{S}) \geq 1$. Since $\mathcal{X}$ is non-empty and $|\mathcal{C}| \geq 2$, we can pick $x_0 \in \mathcal{X}$ and $c_1, c_2 \in \mathcal{C}$ with $c_1(x_0) \neq c_2(x_0)$. Fix $\operatorname{T} \in \mathbb{N}$ and a deterministic adversary-directed online learning rule $\mathbf{A}$, and consider the sequence of instances $\mathrm{S} := (x_0, x_0, \ldots, x_0) \in \mathcal{X}^{\operatorname{T}}$. Let $\hat{y}_1 := \mathbf{A}(\mathrm{S},(1),\emptyset)$ denote $\mathbf{A}$'s first-round prediction on $x_0$, given that the adversary initially selected the instance sequence $\mathrm{S}$. Since $c_1(x_0) \neq c_2(x_0)$, pick $y_1 \in \{c_1(x_0), c_2(x_0)\}$ such that $y_1 \neq \hat{y}_1$. Now, define the sequence of instance-label pairs $\mathcal{S} := \bigl( (x_0, y_1), (x_0, y_1), \ldots, (x_0, y_1) \bigr) \in(\mathcal{X} \times \mathcal{Y})^{\operatorname{T}}$, which is realizable by $\mathcal{C}$. Hence, by construction, we have: $\mathbf{M}(\mathbf{A}; \mathcal{S}) \geq 1$. (2) Next, we claim that if $\operatorname{LD}(\mathcal{C}) < \infty$, then for every $\operatorname{T} \in \mathbb{N}$, we have: $\mathbf{M}^{\star}(\mathcal{C}, \operatorname{T}) \leq \operatorname{LD}(\mathcal{C})$. This follows from Theorem 17 of \cite{daniely2011multiclass}, since the adversary-directed online learning problem is not harder for the learner than the traditional adversarial online learning problem. As a result, combining (1) and (2), if $\operatorname{LD}(\mathcal{C}) < \infty$, then for every $\operatorname{T} \in \mathbb{N}$, we have: $1 \leq \mathbf{M}^{\star}(\mathcal{C}, \operatorname{T}) \leq \operatorname{LD}(\mathcal{C})$, which implies $\mathbf{M}^{\star}(\mathcal{C}, \operatorname{T}) \in \Theta(1)$.\\
For the last item, we proceed as follows. (1) First, note that for every $\operatorname{T} \in \mathbb{N}$, we have: $\mathbf{M}^{\star}(\mathcal{C}, \operatorname{T}) \leq \operatorname{T}$. This follows directly from \autoref{def: optimal-mistake-bound} and \autoref{def: number-of-mistakes}. (2) Next, Lemma~\ref{lemma: T-lower-bound} shows that if $\operatorname{PLD}(\mathcal{C}) = \infty$, then $\mathbf{M}^{\star}(\mathcal{C}, \operatorname{T}) \in \Omega(\operatorname{T})$. As a result, combining (1) and (2), if $\operatorname{PLD}(\mathcal{C}) = \infty$, then $\mathbf{M}^{\star}(\mathcal{C}, \operatorname{T}) \in \Theta(\operatorname{T})$.\\
Subsequently, we proceed with the second item. (1) First, if $\operatorname{LD}(\mathcal{C}) = \infty$, then by Lemma~\ref{lemma: logT-lower-bound}, we have: $\mathbf{M}^{\star}(\mathcal{C}, \operatorname{T}) \in \Omega(\log \operatorname{T})$. (2) Next, Lemma~\ref{lemma: logT-upper-bound} shows that if $\operatorname{PLD}(\mathcal{C}) < \infty$, then $\mathbf{M}^{\star}(\mathcal{C}, \operatorname{T}) \in \mathcal{O}(\log \operatorname{T})$. As a result, combining (1) and (2), if $\operatorname{LD}(\mathcal{C}) = \infty$ and $\operatorname{PLD}(\mathcal{C}) < \infty$, then $\mathbf{M}^{\star}(\mathcal{C}, \operatorname{T}) \in \Theta(\log \operatorname{T})$. This finishes the proof.
\end{proof}

Next, we prove that the finiteness of the perfect Littlestone dimension is necessary for being able to obtain a sub-linear upper bound on the best achievable worst-case total number of mistakes. Formally, we have the following lemma.

\begin{lemma}[The finiteness of the $\operatorname{PLD}$ is necessary] \label{lemma: T-lower-bound}
Let $\mathcal{C} \subseteq \mathcal{Y}^{\mathcal{X}}$ be a concept class. Moreover, suppose that $\operatorname{PLD}(\mathcal{C}) = \infty$. Then, we have:
\begin{equation*}
    \mathbf{M}^{\star}(\mathcal{C}, \operatorname{T}) \in \Omega(\operatorname{T}).
\end{equation*}
\end{lemma}

\begin{proof}
Fix $\operatorname{T} \in \mathbb{N}$. Since $\operatorname{PLD}(\mathcal{C}) = \infty$, there exist $d \geq \operatorname{T}$ and $\mathcal{X}^{\prime\prime} \subseteq \mathcal{X}$ with $|\mathcal{X}^{\prime\prime}| = d$ such that $\operatorname{LD}(\mathcal{C} \restriction_{\mathcal{X}^{\prime\prime}}) \geq d$. Moreover, removing a single point from $\mathcal{X}^{\prime\prime}$ decreases this Littlestone dimension by at most one. Indeed, the instances along any root-to-leaf path of a shattered Littlestone tree are distinct, since a repeated instance would need two distinct labels on some path. Thus, in a shattered Littlestone tree of depth $m$, we can replace the subtree rooted at every node labeled by the removed point with the subtree rooted at one of its children, and truncate the result at depth $m - 1$; every root-to-leaf path loses at most one node, so this gives a shattered Littlestone tree of depth $m - 1$ that avoids the removed point. Hence, removing $d - \operatorname{T}$ points from $\mathcal{X}^{\prime\prime}$, we obtain $\mathcal{X}^{\prime} \subseteq \mathcal{X}$ with $|\mathcal{X}^{\prime}| = \operatorname{T}$ and $\operatorname{LD}(\mathcal{C} \restriction_{\mathcal{X}^{\prime}}) \geq \operatorname{T}$. Let $\mathcal{T}$ be a Littlestone tree of depth $\operatorname{T}$, whose non-leaf nodes are labeled by points of $\mathcal{X}^{\prime}$, that is shattered by $\mathcal{C}$. Next, fix a deterministic adversary-directed online learning rule $\mathbf{A}$. Now, we build an adversarial strategy against $\mathbf{A}$ using $\mathcal{T}$. To do so, we initially select a sequence of instances of size $\operatorname{T}$, namely $\mathrm{S} \in \mathcal{X}^{\operatorname{T}}$, listing each element of $\mathcal{X}^{\prime}$ once, and reveal it to the learner before the game begins. Since the instances along every root-to-leaf path of $\mathcal{T}$ are distinct, each such path visits every element of $\mathcal{X}^{\prime}$ exactly once, so the adversary can follow it. Then, we choose the first instance $x_1$ as the label of the root node of $\mathcal{T}$. Afterward, we receive the first label $\hat{y}_1$ predicted by the learner. By \autoref{def: littlestone-tree}, the root has two outgoing edges with distinct labels in $\mathcal{Y}$, so we can choose an edge label $y_1 \neq \hat{y}_1$ and reveal it to the learner. Indeed, this forces the first mistake. Moreover, we will continue this construction of the adversarial strategy against $\mathbf{A}$ using $\mathcal{T}$ in a similar manner. Indeed, we can force $\operatorname{T}$ mistakes in $\operatorname{T}$ rounds, since every root-to-leaf path of $\mathcal{T}$ has length $\operatorname{T}$. In addition, because $\mathcal{T}$ is shattered by $\mathcal{C}$, there exists a concept in $\mathcal{C}$, which is consistent with the root-to-leaf path we used during the construction of the adversarial strategy. As a result, there exists a sequence of instance-label pairs $\mathcal{S} := \bigl( (x_1, y_1), (x_2, y_2), \ldots, (x_{\operatorname{T}}, y_{\operatorname{T}}) \bigr) \in (\mathcal{X} \times \mathcal{Y})^{\operatorname{T}}$ realizable by $\mathcal{C}$ satisfying $\mathbf{M}(\mathbf{A}; \mathcal{S}) \geq \operatorname{T}$. Since we are able to construct an adversarial strategy against an arbitrary deterministic adversary-directed online learning rule $\mathbf{A}$, we conclude that $\mathbf{M}^{\star}(\mathcal{C}, \operatorname{T}) \geq \operatorname{T}$. Finally, as this holds for every $\operatorname{T} \in \mathbb{N}$, it follows that $\mathbf{M}^{\star}(\mathcal{C},\operatorname{T})\in \Omega(\operatorname{T})$. This finishes the proof.
\end{proof}

Subsequently, we prove that the infiniteness of the Littlestone dimension implies a Logarithmic lower bound on the best achievable worst-case total number of mistakes. Formally, we have the following lemma.

\begin{lemma}[The infiniteness of the $\operatorname{LD}$ implies $\Omega(\log \operatorname{T})$] \label{lemma: logT-lower-bound}
Let $\mathcal{C} \subseteq \mathcal{Y}^{\mathcal{X}}$ be a concept class. Moreover, suppose that $\operatorname{LD}(\mathcal{C}) = \infty$. Then, we have:
\begin{equation*}
    \mathbf{M}^{\star}(\mathcal{C}, \operatorname{T}) \in \Omega(\log \operatorname{T}).
\end{equation*}
\end{lemma}

\begin{proof}
Fix $\operatorname{T} \in \mathbb{N}$. Let $\operatorname{T}^{\prime} = \lfloor \log(\operatorname{T}) \rfloor$. Let $\mathcal{T}$ be a Littlestone tree for $\mathcal{C}$ that witnesses $\operatorname{LD}(\mathcal{C}) \geq \operatorname{T}^{\prime}$ and has minimal depth among all such trees. Note that such a tree should exist since $\operatorname{LD}(\mathcal{C}) = \infty$. Moreover, by minimality, it follows that it has depth $\operatorname{T}^{\prime}$. Let $\mathcal{X}^{\prime}$ be the multiset over $\mathcal{X}$ consisting of the labels of the non-leaf nodes of $\mathcal{T}$. Then, by \autoref{def: ld}, we have $|\mathcal{X}^{\prime}| = 2^{\operatorname{T}^{\prime}} - 1 \leq \operatorname{T}$. Next, fix a deterministic adversary-directed online learning rule $\mathbf{A}$. Now, we build an adversarial strategy against $\mathbf{A}$ using $\mathcal{T}$. To do so, we initially select a sequence of instances of size $\operatorname{T}$, namely $\mathrm{S} \in \mathcal{X}^{\operatorname{T}}$, containing all elements of $\mathcal{X}^{\prime}$, and reveal it to the learner before the game begins. Then, we choose the first instance $x_1$ as the label of the root node of $\mathcal{T}$. Afterward, we receive the first label $\hat{y}_1$ predicted by the learner. By \autoref{def: littlestone-tree}, the root has two outgoing edges with distinct labels in $\mathcal{Y}$, so we can choose an edge label $y_1 \neq \hat{y}_1$ and reveal it to the learner. Indeed, this forces the first mistake. Moreover, we will continue this construction of the adversarial strategy against $\mathbf{A}$ using $\mathcal{T}$ in a similar manner. Indeed, we can force $\operatorname{T}^{\prime}$ mistakes in $\operatorname{T}$ rounds, since every root-to-leaf path of $\mathcal{T}$ has length $\operatorname{T}^{\prime}$. In addition, because $\mathcal{T}$ is shattered by $\mathcal{C}$, there exists a concept in $\mathcal{C}$, which is consistent with the root-to-leaf path we used during the construction of the adversarial strategy. In the remaining $\operatorname{T} - \operatorname{T}^{\prime}$ rounds, we present the remaining entries of $\mathrm{S}$, labeled by this concept. As a result, there exists a sequence of instance-label pairs $\mathcal{S} := \bigl( (x_1, y_1), (x_2, y_2), \ldots, (x_{\operatorname{T}}, y_{\operatorname{T}}) \bigr) \in (\mathcal{X} \times \mathcal{Y})^{\operatorname{T}}$ realizable by $\mathcal{C}$ satisfying $\mathbf{M}(\mathbf{A}; \mathcal{S}) \geq \operatorname{T}^{\prime} = \lfloor \log(\operatorname{T}) \rfloor$. Since we are able to construct an adversarial strategy against an arbitrary deterministic adversary-directed online learning rule $\mathbf{A}$, we conclude that $\mathbf{M}^{\star}(\mathcal{C}, \operatorname{T}) \geq \lfloor \log(\operatorname{T}) \rfloor$. Finally, as this holds for every $\operatorname{T} \in \mathbb{N}$, it follows that $\mathbf{M}^{\star}(\mathcal{C},\operatorname{T})\in \Omega(\log \operatorname{T})$. This finishes the proof.
\end{proof}

Finally, we restate for convenience the proposition from the main text, namely Proposition~\ref{proposition: tightness}, and prove it.

\begin{proposition} \label{proposition: tightness_2}
For every $d \in \mathbb{N}$, there exists a concept class $\mathcal{C} \subseteq \{-1, 1\}^\mathcal{X}$ with $\operatorname{PLD}(\mathcal{C}) = \operatorname{VC}(\mathcal{C}) = d$ such that $\mathbf{M}^{\star}(\mathcal{C},\operatorname{T}) \geq c \, d \log (\operatorname{T} / d)$ for every $\operatorname{T} \geq d$, where $c > 0$ is a universal constant.
\end{proposition}

\begin{proof}
We consider separately the cases $d = 1$ and $d \geq 2$. First, we consider the case $d = 1$. Let $\mathcal{C} \subseteq {\{-1, 1\}}^{\mathbb{N}}$ be the class of thresholds over $\mathbb{N}$, which satisfies $\operatorname{PLD}(\mathcal{C}) = \operatorname{VC}(\mathcal{C}) = 1$ and $\operatorname{LD}(\mathcal{C}) = \infty$. Then, the proof of Lemma~\ref{lemma: logT-lower-bound} gives
\begin{equation*}
    \mathbf{M}^{\star}(\mathcal{C},\operatorname{T}) \geq \lfloor \log \operatorname{T} \rfloor \geq \frac{1}{4} \log \operatorname{T}
\end{equation*}
for every $\operatorname{T} \in \mathbb{N}$, and the claim follows.\\

Subsequently, we proceed with the case of $d \geq 2$. Fix $d \in \mathbb{N} \setminus \{1\}$. Let $\mathcal{X}$ be any linearly ordered infinite set. Define $\mathcal{C}$ to be the class of all $\{-1, 1\}$-valued functions on $\mathcal{X}$ that change sign at most $d - 1$ times along the linear order. It is standard that $\operatorname{PLD}(\mathcal{C}) = \operatorname{VC}(\mathcal{C}) = d$.

Next, fix $\operatorname{T} \in \mathbb{N}$ such that $\operatorname{T} \geq d$. Define $\operatorname{T}^{\prime}$ as follows.
\begin{equation*}
    \operatorname{T}^{\prime} := \Bigl\lfloor \frac{\operatorname{T}}{d - 1} \Bigr\rfloor.
\end{equation*}
Now, choose pairwise disjoint finite intervals
\begin{equation*}
    B_i = \{ x_{i, 1} < x_{i, 2} < \cdots < x_{i, \operatorname{T}^{\prime}} \} \subseteq \mathcal{X}, \qquad i \in [d - 1],
\end{equation*}
such that for every $i \in [d - 2]$, every point in $B_i$ precedes every point in $B_{i + 1}$. Based on this, define $\mathrm{S}$ as follows.
\begin{equation*}
    \mathrm{S} := \bigcup_{i=1}^{d - 1} B_i,
\end{equation*}
so that $|\mathrm{S}| = (d - 1) \, \operatorname{T}^{\prime} \leq \operatorname{T}$. 

Next, for each $\theta = (\theta_1, \theta_2, \ldots, \theta_{d-1}) \in \{ 0, 1, \ldots, \operatorname{T}^{\prime} \}^{d-1}$, define the hypothesis $h_{\theta} \in \{-1, 1\}^{\mathrm{S}}$ by
\begin{equation*}
    h_{\theta}(x_{i, j}) :=
    \begin{cases}
        -1, & \text{if $i$ is odd and} \; j \leq \theta_i,\\
        1, & \text{if $i$ is odd and} \; j > \theta_i,\\[1.5mm]
        1, & \text{if $i$ is even and} \; j \leq \theta_i,\\
        -1, & \text{if $i$ is even and} \; j > \theta_i.
    \end{cases}
\end{equation*}
Based on the definition above, for every $x_{i, j} \in \mathrm{S}$, we have $h_{\theta}(x_{i, j}) = (-1)^{i + \mathds{1}\{j > \theta_i\}}$, and the exponent $i + \mathds{1}\{j > \theta_i\}$ is non-decreasing along the linearly ordered set $\mathrm{S}$ and takes values in $\{1, 2, \ldots, d\}$. Hence, each $h_{\theta}$ changes sign at most $d - 1$ times along the linearly ordered set $\mathrm{S}$. Therefore, we have
\begin{equation*}
    \mathcal{H} := \Big\{ h_\theta \mid \theta \in \{0, 1, \ldots, \operatorname{T}^{\prime}\}^{d-1} \Big\} \subseteq \mathcal{C}|_{\mathrm{S}}.
\end{equation*}

Afterward, we describe an adversarial strategy. Before the game begins, the adversary presents to the learner a sequence of length $\operatorname{T}$ consisting of the points of $\mathrm{S}$, followed by $\operatorname{T} - |\mathrm{S}|$ copies of $x_{1,1}$. For each block $i \in [d - 1]$, the adversary maintains a non-empty feasible set
\begin{equation*}
    S_i \subseteq \{ 0, 1, \ldots, \operatorname{T}^{\prime} \}    
\end{equation*}
of possible values of $\theta_i$. Initially, we have
\begin{equation*}
    S_i = \{ 0, 1, \ldots, \operatorname{T}^{\prime} \} \qquad \text{for all} \; i \in [d - 1].
\end{equation*}
The adversary processes the blocks one by one. Fix a block $i$. As long as $|S_i| \geq 2$, let
\begin{equation*}
   a_i := \min S_i, \qquad b_i := \max S_i, \qquad j_i := \Bigl\lceil \frac{a_i + b_i}{2} \Bigr\rceil,
\end{equation*}
and present the instance $x_{i, j_i}$ to the learner. Suppose first that $i$ is odd. Then for every $\theta_i \in S_i$, we have
\begin{equation*}
    h_\theta(x_{i,j_i})=
    \begin{cases}
        1, & \theta_i < j_i,\\
        -1, & \theta_i \geq j_i.
    \end{cases}
\end{equation*}
Hence, if the learner predicts $-1$, the adversary reveals $1$ and updates
\begin{equation*}
    S_i \leftarrow S_i \cap \{ 0, 1, \ldots, j_i-1 \},
\end{equation*}
whereas, if the learner predicts $1$, the adversary reveals $-1$ and updates
\begin{equation*}
    S_i \leftarrow S_i \cap \{ j_i, j_i+1, \ldots, \operatorname{T}^{\prime} \}.
\end{equation*}
In either case, the revealed label is opposite to the learner's prediction, and the new feasible set has size at least $ \lfloor |S_i|/2 \rfloor$.

If $i$ is even, the argument is identical with the two labels interchanged:
\begin{equation*}
    h_\theta(x_{i,j_i})=
    \begin{cases}
        -1, & \theta_i < j_i,\\
        1, & \theta_i \geq j_i.
    \end{cases}
\end{equation*}
So, again, the adversary can force a mistake while preserving at least half of the feasible thresholds.

Therefore, on each block $i$, starting from $|S_i| = \operatorname{T}^{\prime} + \, 1$, the adversary can force at least
\begin{equation*}
    \bigl\lfloor \log_2 (\operatorname{T}^{\prime} + 1) \bigr\rfloor
\end{equation*}
mistakes before $S_i$ becomes a singleton. Thus, summing over all $d - 1$ blocks, the total number of mistakes is at least
\begin{equation*}
   (d - 1) \, \bigl\lfloor \log_2 (\operatorname{T}^{\prime} + 1) \bigr\rfloor. 
\end{equation*}
Indeed, at every stage, each feasible set $S_i$ remains non-empty. Hence, there exists
\begin{equation*}
   \theta = (\theta_1, \theta_2, \ldots, \theta_{d-1}) \in S_1 \times S_2 \times \cdots \times S_{d-1} 
\end{equation*}
consistent with all labels revealed so far. In the remaining rounds, the adversary presents the remaining entries, labeled by $h_{\theta}$ for such a $\theta$. Thus, the entire sequence played by the adversary is realizable by $h_{\theta} \in \mathcal{H} \subseteq \mathcal C|_{\mathrm S}$, and hence
\begin{equation*}
    \mathbf{M}^{\star}(\mathcal{C},\operatorname{T}) \geq (d - 1) \, \bigl\lfloor \log_2(\operatorname{T}^{\prime} + 1) \bigr\rfloor
    = (d - 1) \, \biggl\lfloor \log_2 \Bigl( \Bigl\lfloor \frac{\operatorname{T}}{d - 1}\Bigr\rfloor + 1 \Bigr) \biggr\rfloor.
\end{equation*}
Therefore, since $d - 1 \geq d/2$ and $\lfloor \log_2(q + 1) \rfloor \geq \frac{1}{2} \log_2(q + 1) \geq \frac{1}{2} \log_2(\operatorname{T}/d)$ for $q := \operatorname{T}^{\prime} \geq 1$, we obtain $\mathbf{M}^{\star}(\mathcal{C},\operatorname{T}) \geq \frac{d}{4} \log(\operatorname{T}/d)$, which proves the claim with $c = 1/4$. This finishes the proof.
\end{proof}

%% file: Appendix/Agnostic.tex
\section{Agnostic Setting} \label{Agnostic Setting}

First, we restate the main theorem in the agnostic setting for simplicity, and then we provide its proof.

\begin{theorem} \label{theorem_2}
Let $\mathcal{C} \subseteq \mathcal{Y}^{\mathcal{X}}$ be a concept class such that $|\mathcal{C}| \geq 2$. Then, the following holds.
\begin{align*}
    \mathbf{R}^{\star}(\mathcal{C}, \operatorname{T}) \in
    \begin{cases}
        \widetilde{\Theta}(\sqrt{\operatorname{T}}), & \operatorname{PLD}(\mathcal{C}) < \infty, \\[4pt]
        \Theta(\operatorname{T}), & \operatorname{PLD}(\mathcal{C}) = \infty.
	\end{cases}
\end{align*}
\end{theorem}

\begin{proof}
We start with the first item. (1) First, if $|\mathcal{C}| \geq 2$ and $\operatorname{PLD}(\mathcal{C}) < \infty$, then by Lemma~\ref{lemma: sqrt-T-lower-bound}, we have: $\mathbf{R}^{\star}(\mathcal{C}, \operatorname{T}) \in \Omega(\sqrt{\operatorname{PLD}(\mathcal{C}) \operatorname{T}})$. (2) Next, Lemma~\ref{lemma: sqrt-T-upper-bound} shows that if $\operatorname{PLD}(\mathcal{C}) < \infty$, then $\mathbf{R}^{\star}(\mathcal{C}, \operatorname{T}) \in \widetilde{\mathcal{O}}(\sqrt{\operatorname{PLD}(\mathcal{C}) \operatorname{T}})$. As a result, combining (1) and (2), if $|\mathcal{C}| \geq 2$ and $\operatorname{PLD}(\mathcal{C}) < \infty$, then $\mathbf{R}^{\star}(\mathcal{C}, \operatorname{T}) \in \widetilde{\Theta}(\sqrt{\operatorname{PLD}(\mathcal{C}) \operatorname{T}})$.\\
For the last item, we proceed as follows. (1) First, note that for every $\operatorname{T} \in \mathbb{N}$, we have: $\mathbf{R}^{\star}(\mathcal{C}, \operatorname{T}) \leq \operatorname{T}$. This follows directly from \autoref{def: expected-number-of-mistakes}, \autoref{def: expected-regret}, and \autoref{def: optimal-expected-regret}. (2) Next, similar to Lemma~\ref{lemma: T-lower-bound}, we can show that if $\operatorname{PLD}(\mathcal{C}) = \infty$, then $\mathbf{R}^{\star}(\mathcal{C}, \operatorname{T}) \in \Omega(\operatorname{T})$. In particular, we only need to consider randomized rules in the proof of Lemma~\ref{lemma: T-lower-bound}. As a result, combining (1) and (2), if $\operatorname{PLD}(\mathcal{C}) = \infty$, then $\mathbf{R}^{\star}(\mathcal{C}, \operatorname{T}) \in \Theta(\operatorname{T})$. This finishes the proof.
\end{proof}

Subsequently, we demonstrate that the $\widetilde{\mathcal{O}}(\sqrt{\operatorname{T}})$ upper bound on the minimax expected regret becomes achievable, assuming the finiteness of the perfect Littlestone dimension. Formally, we have the following lemma.

\begin{lemma}[The finiteness of the $\operatorname{PLD}$ implies $\widetilde{\mathcal{O}}(\sqrt{\operatorname{T}})$] \label{lemma: sqrt-T-upper-bound}
Let $\mathcal{C} \subseteq \mathcal{Y}^{\mathcal{X}}$ be a concept class. Moreover, suppose that $\operatorname{PLD}(\mathcal{C}) < \infty$. Then, we have:
\begin{equation*}
    \mathbf{R}^{\star}(\mathcal{C}, \operatorname{T}) \in \widetilde{\mathcal{O}}(\sqrt{\operatorname{PLD}(\mathcal{C}) \operatorname{T}}).
\end{equation*}
\end{lemma}

\begin{proof}
If $\operatorname{T} < \operatorname{PLD}(\mathcal{C})$, the trivial bound $\mathbf{R}^{\star}(\mathcal{C}, \operatorname{T}) \leq \operatorname{T} \leq \sqrt{\operatorname{PLD}(\mathcal{C}) \operatorname{T}}$ suffices. Hence, assume $\operatorname{T} \geq \operatorname{PLD}(\mathcal{C})$.

Fix $\operatorname{T} \in \mathbb{N}$, and a sequence of instance-label pairs $\mathcal{S}$ of size $\operatorname{T}$, namely, $\mathcal{S} \in (\mathcal{X} \times \mathcal{Y})^{\operatorname{T}}$. Moreover, denote by $\mathrm{S}$ the sequence of instances of size $\operatorname{T}$ extracted from $\mathcal{S}$, which is presented by the adversary to the learner before the game starts. In addition, take $c^{\star}$ as follows: $c^{\star} \in \argmin_{c \in \mathcal{C}} \, \sum_{t = 1}^{\operatorname{T}} \mathds{1} \big\{ c(\mathcal{S}[t, 1]) \neq \mathcal{S}[t, 2] \big\}$. Indeed, since $\operatorname{T} \in \mathbb{N}$, a minimizer exists. Furthermore, let $\mathcal{I}^{\star}$ denote the increasing sub-sequence of $(1, 2, \ldots, \operatorname{T})$ consisting of all rounds on which $c^{\star}$ is correct.

Now, by Lemma~\ref{lemma: logT-upper-bound}, there exists a deterministic rule with the following guarantee: $\mathbf{M}^{\star}(\mathcal{C}, \operatorname{T}) \leq \operatorname{d} := \operatorname{PLD}(\mathcal{C}) \, \log \big ( \frac{ e \operatorname{T}}{\max\{1, \operatorname{PLD}(\mathcal{C})\}} \big )$. In particular, this algorithm updates its state, namely $\mathbf{S}_t$ and $\mathcal{V}_t$, only on a mistake. Moreover, consider running this algorithm against a realizable adversary that plays according to the sequence $\big( \mathcal{S}[\mathcal{I}^{\star}[1]], \mathcal{S}[\mathcal{I}^{\star}[2]], \ldots, \mathcal{S}[\mathcal{I}^{\star}[|\mathcal{I}^{\star}|]] \big)$, but where the larger sequence $\mathrm{S}$, rather than the sequence $\big( \mathcal{S}[\mathcal{I}^{\star}[1], 1], \mathcal{S}[\mathcal{I}^{\star}[2], 1], \ldots, \mathcal{S}[\mathcal{I}^{\star}[|\mathcal{I}^{\star}|], 1] \big)$, is provided to the algorithm before the game begins. Let $\mathcal{J}^{\star}$ be the subsequence of $\mathcal{I}^{\star}$ containing indices on which the algorithm makes a mistake. Since the proof of Lemma~\ref{lemma: logT-upper-bound} only uses that the presented instances lie in $\mathbf{S}_0$ and that the revealed labels are realizable, it also applies to this run, and hence we have: $|\mathcal{J}^{\star}| \leq \operatorname{d}$.

Next, consider a collection of $\operatorname{N}$ experts indexed by all increasing sub-sequences of $(1, 2, \ldots, \operatorname{T})$ of size at most $\operatorname{d}$. In particular, the expert corresponding to each sequence $\mathcal{J}$ simulates the above deterministic algorithm by performing its update rule only at times in $\mathcal{J}$ in order. By Stirling's approximation, we have: $\log \operatorname{N} \leq \operatorname{d} \, \log ( \tfrac{e \operatorname{T}}{\max\{1, \operatorname{d}\}} )$. By construction, the expert corresponding to $\mathcal{J}^{\star}$ predicts exactly as the above run on every round in $\mathcal{I}^{\star}$, and hence it makes at most $\operatorname{d}$ more mistakes than $c^{\star}$. Therefore, by applying the randomized exponentially weighted average forecaster \cite[Chapter~4]{cesa2006prediction} to this expert class, we obtain an algorithm $\mathbf{A}$ having $\mathrm{S}$ as an input with the following guarantee:
\begin{equation*}
    \widebar{\mathbf{M}}(\mathbf{A}; \mathcal{S})
    \leq \sum_{t = 1}^{\operatorname{T}} \mathds{1} \big \{ c^{\star}(\mathcal{S}[t, 1]) \neq \mathcal{S}[t, 2] \big \} + \operatorname{d} + \sqrt{\operatorname{T} \operatorname{d} \log \bigg( \frac{e \operatorname{T}}{\max\{1, \operatorname{d}\}} \bigg)}.
\end{equation*}
This implies that
\begin{align*}
        \mathbf{R}(\mathbf{A}; \mathcal{S}; \mathcal{C}) \leq \operatorname{d} + \sqrt{\operatorname{T} \operatorname{d} \log \bigg( \frac{e \operatorname{T}}{\max\{1, \operatorname{d}\}} \bigg)} \leq \operatorname{PLD}(\mathcal{C}) \, \log \Bigg( \frac{e \operatorname{T}}{\max\{1, \operatorname{PLD}(\mathcal{C})\}} \Bigg) \; +
        \\ \sqrt{\operatorname{T} \, \operatorname{PLD}(\mathcal{C}) \, \log \bigg( \frac{e \operatorname{T}}{\max\{1, \operatorname{PLD}(\mathcal{C})\}} \bigg) \, \log \Bigg( \frac{e \operatorname{T}}{\max \Big\{ 1, \operatorname{PLD}(\mathcal{C}) \, \log \big( \frac{e \operatorname{T}}{\max\{1, \operatorname{PLD}(\mathcal{C})\}} \big ) \Big\}} \Bigg )} \;\;.
\end{align*}

Finally, combining this bound for $\operatorname{T} \geq \operatorname{PLD}(\mathcal{C})$ with the trivial bound for smaller horizons, it follows that $\mathbf{R}^{\star}(\mathcal{C}, \operatorname{T}) \in \widetilde{\mathcal{O}} \big ( \sqrt{\operatorname{PLD}(\mathcal{C}) \operatorname{T}} \big )$. This finishes the proof.
\end{proof}

Eventually, we prove a lower bound, stating $\mathbf{R}^{\star}(\mathcal{C}, \operatorname{T}) \in \Omega(\sqrt{\operatorname{PLD}(\mathcal{C})\operatorname{T}})$. Formally, we have the following lemma.

\begin{lemma} \label{lemma: sqrt-T-lower-bound}
Let $\mathcal{C} \subseteq \mathcal{Y}^{\mathcal{X}}$ be a concept class such that $|\mathcal{C}| \geq 2$ and $\operatorname{PLD}(\mathcal{C}) < \infty$. Then, we have:
\begin{equation*}
    \mathbf{R}^{\star}(\mathcal{C}, \operatorname{T}) \in \Omega \Big( \sqrt{\operatorname{PLD}(\mathcal{C})\operatorname{T}} \Big).
\end{equation*}
\end{lemma}

\begin{proof}
First, define $\operatorname{d}$ as follows: $\operatorname{d} := \operatorname{PLD}(\mathcal{C}) < \infty$. Note that based on the assumption that $|\mathcal{C}| \geq 2$, we have: $\operatorname{d} \geq 1$. Let $\mathcal{T}$ be a Littlestone tree witnessing $\operatorname{PLD}(\mathcal{C}) = \operatorname{d}$. Let $\mathcal{S} = \{x_1, x_2, \ldots, x_{\operatorname{d}} \} \subseteq \mathcal{X}$ be the set of all node labels of $\mathcal{T}$. Note that based on \autoref{def: pld}, we have: $|\mathcal{S}| = \operatorname{d}$. Moreover, since $\mathcal{T}$ is shattered, the instances along every root-to-leaf path of $\mathcal{T}$ are distinct (see the proof of Lemma~\ref{lemma: T-lower-bound}), and hence every root-to-leaf path of $\mathcal{T}$ visits each of $x_1, x_2, \ldots, x_{\operatorname{d}}$ exactly once. Fix $\operatorname{T} \in \mathbb{N}$ such that $\operatorname{T} / \operatorname{d} = \lfloor \operatorname{T} / \operatorname{d} \rfloor$. Also, let $k \in \mathbb{N}$ satisfying $\operatorname{T} = k \times \operatorname{d}$. Subsequently, construct $\textbf{y} = \big ( y_1, y_2, \dots, y_{\operatorname{T}} \big )$ such that for every $i \in [\operatorname{T}]$, we have: we sample $y_{i}$ from $B(1/2)$, where $B(1/2)$ is a Bernoulli distribution. Based on these, construct $\mathcal{S}^{\prime} = \big ( x_1^{1}, x_2^{1}, \dots, x_{k}^{1}, x_1^{2}, x_2^{2}, \dots, x_{k}^{2}, \dots, x_1^{\operatorname{d}}, x_2^{\operatorname{d}}, \dots, x_{k}^{\operatorname{d}} \big )$ and $\textbf{y}^{\prime} = \big ( y_1^{1}, y_2^{1}, \dots, y_{k}^{1}, y_1^{2}, y_2^{2}, \dots, y_{k}^{2}, \dots, y_1^{\operatorname{d}}, y_2^{\operatorname{d}}, \dots, y_{k}^{\operatorname{d}} \big )$, together with a root-to-leaf path $v_1, v_2, \ldots, v_{\operatorname{d}+1}$ of $\mathcal{T}$, as follows. Let $v_1$ be the root of $\mathcal{T}$. For every $i \in [\operatorname{d}]$ and every $j \in [k]$, $x_{j}^{i}$ is the label of $v_i$, and $y_{j}^{i}$ is the label of the left outgoing edge of $v_i$ if $y_{(i-1)k + j} = 1$, and the label of the right outgoing edge of $v_i$ otherwise. Then, $v_{i+1}$ is the left child of $v_i$ if at least $k/2$ of $y_{1}^{i}, y_{2}^{i}, \dots, y_{k}^{i}$ are the label of the left outgoing edge of $v_i$, and the right child of $v_i$ otherwise. Let $\mathbf{A}$ be any randomized adversary-directed online learning rule. We first present to the learner, before starting the game, a fixed sequence of length $\operatorname{T}$, not depending on $\textbf{y}$, in which each of $x_1, x_2, \ldots, x_{\operatorname{d}}$ appears exactly $k$ times; since every root-to-leaf path of $\mathcal{T}$ visits each of these points exactly once, $\mathcal{S}^{\prime}$ is a reordering of this sequence. Then, we choose the first index as an index of $\mathcal{S}^{\prime}[1]$ in this sequence. Afterward, we receive the first label $\hat{y}_1$ chosen by the learner. Next, we reveal $\textbf{y}^{\prime}[1]$ to the learner. Moreover, we will continue this based on $\mathcal{S}^{\prime}$, and $\textbf{y}^{\prime}$. Note that the order of the instances depends on the labels revealed so far; this is where the adaptive choice of the order is used. Now, for every $i \in [\operatorname{d}]$, define $r_i := \sum_{t \in [k]} y_{(i-1)k + t}$. So, for every $i \in [\operatorname{d}]$, we have:
\begin{align*}
    \min_{y \; \in \; \{ Y_1, Y_2 \}} \; \sum_{t = 1}^{k} \mathds{1} \{ y \neq y_{t}^{i} \} = \begin{cases} 
      k-r_i & r_i \geq k/2 \\
      r_i & r_i < k/2
   \end{cases}
\end{align*}
Above, $Y_1, Y_2$ are coming from the edge labels of $\mathcal{T}$ that correspond to the chosen node.

Now, for every $i \in [\operatorname{d}]$, we analyze $\mathbb{E}[|r_i - k/2|]$. Notice that since $r_i$ is the sum of $k$ i.i.d. random variables that are either $0$ or $1$ with a constant factor of $k/2$ subtracted, this is equivalent to adding $k$ i.i.d. random variables that are either $-1$ or $1$ and dividing by $2$. With this observation, we use Khinchine's inequality to derive a lower bound of $\sqrt{\frac{k}{8}}$ on $\mathbb{E}[|r_i - k/2|]$. Therefore, we have: $\mathbb{E}[\mathbf{R}(\mathbf{A}; \mathcal{S}^{\prime\prime}; \mathcal{C})] \geq \operatorname{T} / 2 - \operatorname{d} \times \Big ( \frac{k}{2} - \sqrt{\frac{k}{8}} \Big ) = \sqrt{\frac{\operatorname{d}\operatorname{T}}{8}} = \sqrt{\frac{\operatorname{PLD}(\mathcal{C})\operatorname{T}}{8}}$. Here, $\mathcal{S}^{\prime\prime}$ is the sequence of instance-label pairs played above, and the expectation is over $\textbf{y}$. Indeed, in every round, the revealed label is a fresh uniformly random choice between two distinct labels, so the learner errs with probability at least $1/2$; on the other hand, a concept consistent with the root-to-leaf path $v_1, v_2, \ldots, v_{\operatorname{d}+1}$, which exists since $\mathcal{T}$ is shattered, takes the majority label of each block, and hence it errs exactly $\min\{r_i, k - r_i\}$ times on block $i$. As a result, we have: $\sup_{\substack{\mathcal{S} \; \in \; (\mathcal{X} \times \mathcal{Y})^{\operatorname{T}}}} \mathbf{R}(\mathbf{A}; \mathcal{S}; \mathcal{C}) \geq \sqrt{\frac{\operatorname{PLD}(\mathcal{C})\operatorname{T}}{8}}$. Since we are able to construct an adversarial strategy for an arbitrary randomized adversary-directed online learning rule $\mathbf{A}$, we conclude $\mathbf{R}^{\star}(\mathcal{C}, \operatorname{T}) \geq \sqrt{\frac{\operatorname{PLD}(\mathcal{C})\operatorname{T}}{8}}$. If $\operatorname{d}$ does not divide $\operatorname{T} \geq \operatorname{d}$, we use the same construction with $k := \lfloor \operatorname{T}/\operatorname{d} \rfloor$, and we play the remaining $\operatorname{T} - k \operatorname{d}$ rounds last, on additional copies of $x_1$ in the presented sequence, labeled by a concept consistent with the path $v_1, v_2, \ldots, v_{\operatorname{d}+1}$; since $k \operatorname{d} \geq \operatorname{T}/2$, this gives $\mathbf{R}^{\star}(\mathcal{C}, \operatorname{T}) \geq \sqrt{\operatorname{d} \operatorname{T}/16}$. As a result, we have: $\mathbf{R}^{\star}(\mathcal{C}, \operatorname{T}) \in \Omega(\sqrt{\operatorname{PLD}(\mathcal{C})\operatorname{T}})$. This finishes the proof.
\end{proof}

%% file: Appendix/Relationships.tex
\section{On the Relationship Between the Perfect Littlestone Dimension and Other Combinatorial Complexity Parameters} \label{Relationships}

This section provides results on the relationship between the perfect Littlestone dimension and related combinatorial complexity parameters. We begin by defining new combinatorial complexity parameters in \autoref{More on Combinatorial Complexity Parameters}. Then, we present our main results in this section in \autoref{Main Results on Relationships}.

\subsection{More on Combinatorial Complexity Parameters} \label{More on Combinatorial Complexity Parameters}

We begin with the definition of the $\operatorname{DS}$ dimension.

\begin{definition} [$i$-neighbor] \label{def:i-neighbor}
Let $\mathscr{Y}$ be a non-empty set. Let $f, g \in \mathscr{Y}^{d}$ for some $d \in \mathbb{N}$. For every $i \in [d]$, we say that $f$ and $g$ are $i$-neighbors if $f_i \neq g_i$ and $\forall_{j \in [d] \setminus \{i\}} \; f_j = g_j$.
\end{definition}

\begin{definition}[$\operatorname{DS}$-shattered sequence (pseudo-cube) \cite{brukhim2022characterization}] \label{def: ds-shattered}
Let $\mathcal{C} \subseteq \mathcal{Y}^\mathcal{X}$ be a concept class. Let $S \in \mathcal{X}^{d}$ be a sequence of instances for some $d \in \mathbb{N}$. We say that $S$ is \emph{$\operatorname{DS}$-shattered} by $\mathcal{C}$, if there exists a non-empty $F \subseteq \mathcal{C}$ with $|F| < \infty$ such that for all $f \in F_{S}$ and for all $i \in [d]$, $f$ has at least one $i$-neighbor in $F_{S}$, where $F_{S} := \{ (g(S[1]), \ldots, g(S[d])) \mid g \in F \}$.
\end{definition}

\begin{definition}[$\operatorname{DS}$ dimension \cite{daniely2014optimal, brukhim2022characterization}] \label{def: ds-dim}
Let $\mathcal{C} \subseteq \mathcal{Y}^\mathcal{X}$ be a concept class. The \emph{$\operatorname{DS}$ dimension} of $\mathcal{C}$, denoted by $\operatorname{DS}(\mathcal{C}) \in \overline{\mathbb{N}} \cup \{0\}$, is defined as the $\sup_{d \in \mathbb{N} \cup \{0\}}$ such that there exists a sequence of instances $S \in \mathcal{X}^{d}$ that is $\operatorname{DS}$-shattered by $\mathcal{C}$. Also, if $\mathcal{C} = \emptyset$, we have: $\operatorname{DS}(\mathcal{C}) = 0$.
\end{definition}

Next, we provide the definition of the Level-constrained Littlestone dimension.

\begin{definition} [Level-constrained Littlestone Dimension \cite{hanneke2024multiclass}] \label{def: lld}
Let $\mathcal{C} \subseteq \mathcal{Y}^\mathcal{X}$ be a concept class. The Level-constrained Littlestone dimension of $\mathcal{C}$, denoted by $\operatorname{LLD}(\mathcal{C}) \in \overline{\mathbb{N}} \cup \{0\}$, is defined as the $\sup_{d \in \mathbb{N} \cup \{0\}}$ such that there exists a Littlestone tree $\mathcal{T}$ of depth $d$ for $\mathcal{C}$ that all nodes at each level are labeled by the same element of $\mathcal{X}$, which is shattered by $\mathcal{C}$. Also, if $\mathcal{C} = \emptyset$, we have: $\operatorname{LLD}(\mathcal{C}) = 0$.
\end{definition}

Finally, we provide the definition of the graph dimension.

\begin{definition}[Graph Shattered] \label{def: graph-shattered}
Let $\mathcal{C} \subseteq \mathcal{Y}^\mathcal{X}$ be a concept class. Let $S \subseteq \mathcal{X}$ be a set of instances. We say that $S$ is \emph{G-shattered} by $\mathcal{C}$, if there exists $f : S \rightarrow \mathcal{Y}$ such that for every $T \subseteq S$ there exists $c \in \mathcal{C}$ such that:
\begin{equation*}
    \forall_{x \in T} \; c(x) = f(x) \; \text{and} \; \forall_{x \in S - T} \; c(x) \neq f(x)
\end{equation*}
\end{definition}

\begin{definition}[Graph Dimension] \label{def: graph-dim}
Let $\mathcal{C} \subseteq \mathcal{Y}^\mathcal{X}$ be a concept class. The \emph{Graph dimension} of $\mathcal{C}$, denoted by $\operatorname{G}(\mathcal{C}) \in \overline{\mathbb{N}} \cup \{0\}$, is defined as the $\sup_{d \in \mathbb{N} \cup \{0\}}$ such that there exists a set of instances $S \subseteq \mathcal{X}$ of size $d$ that is G-shattered by $\mathcal{C}$. Also, if $\mathcal{C} = \emptyset$, we have: $\operatorname{G}(\mathcal{C}) = 0$.
\end{definition}

\subsection{Main Results on Learnability Separations} \label{Main Results on Relationships}

Our first result in this section shows that, for every concept class $\mathcal{C} \subseteq \mathcal{Y}^{\mathcal{X}}$, its perfect Littlestone dimension is at least its Level-constrained Littlestone dimension. Moreover, perhaps surprisingly, we establish a lower bound on the Level-constrained Littlestone dimension of $\mathcal{C}$ in terms of its perfect Littlestone dimension. Both results are given in Theorem~\ref{theorem: lld-result}.

\begin{theorem} \label{theorem: lld-result}
Let $\mathcal{C} \subseteq \mathcal{Y}^{\mathcal{X}}$ be a concept class. If $2 \leq \operatorname{PLD}(\mathcal{C}) < \infty$, then we have:
\begin{equation*}
    \Bigg \lfloor \sqrt{\frac{2 (\operatorname{PLD}(\mathcal{C}) - 1)}{\log ( \operatorname{PLD}(\mathcal{C}) ) }} \Bigg \rfloor \leq \operatorname{LLD}(\mathcal{C}) \leq \operatorname{PLD}(\mathcal{C}).
\end{equation*}
Moreover, if $\operatorname{PLD}(\mathcal{C}) = \infty$, then $\operatorname{LLD}(\mathcal{C}) = \infty$.
\end{theorem}

\begin{proof}
First, we prove that for every concept class $\mathcal{C} \subseteq \mathcal{Y}^\mathcal{X}$, we have: $\operatorname{LLD}(\mathcal{C}) \leq \operatorname{PLD}(\mathcal{C})$. To see this, note that the definition of the Level-constrained Littlestone dimension \autoref{def: lld} is more restricted compared to the definition of the perfect Littlestone dimension \autoref{def: pld}. As a result, for every concept class $\mathcal{C} \subseteq \mathcal{Y}^\mathcal{X}$, we have: $\operatorname{LLD}(\mathcal{C}) \leq \operatorname{PLD}(\mathcal{C})$.

We now continue with the proof of the left inequality. Define $d$ as follows: $d := \operatorname{PLD}(\mathcal{C})$, and note that $d \geq 2$. Let $\mathcal{T}$ be a Littlestone tree for $\mathcal{C}$ of depth $d$ witnessing $\operatorname{PLD}(\mathcal{C}) = d$. Also, let $\mathcal{X}^{\prime} \subseteq \mathcal{X}$ be the set of labels of the non-leaf nodes of $\mathcal{T}$. Then, by \autoref{def: pld}, we have $|\mathcal{X}^{\prime}| = d$.

Subsequently, we show how to extract from $\mathcal{T}$ a Level-constrained Littlestone tree of the desired depth. First, we construct a Level-constrained Littlestone tree of depth $1$. Any non-leaf node of $\mathcal{T}$, together with its two outgoing edges, produces a Level-constrained Littlestone tree of depth $1$. Next, we construct a Level-constrained Littlestone tree of depth $2$. Consider the leftmost $d+1$ consecutive nodes at the level $d-1$ of $\mathcal{T}$. Each such node is labeled by an instance in $\mathcal{X}^{\prime}$. Since there are only $d$ possible labels in $\mathcal{X}^{\prime}$, by the pigeonhole principle, two of these $d+1$ nodes, say $p_1, p_2$, are labeled by the same instance. Let $u$ be the least common ancestor of $p_1$ and $p_2$. Then the sub-tree induced by $u$ and these two nodes produces a Level-constrained Littlestone tree of depth $2$. Subsequently, we construct a Level-constrained Littlestone tree of depth $3$. Take the leftmost $2^{\lceil \log_2(d+1) \rceil} \times \big( d \cdot (d-1) + 1 \big)$ consecutive nodes at the level $d-1$ of $\mathcal{T}$, and partition them into $d \cdot (d-1) + 1$ blocks each containing $2^{\lceil \log_2(d+1) \rceil}$ consecutive nodes. By the depth $2$ argument, from each block we can extract a Level-constrained tree of depth $2$ consisting of two non-leaf nodes. Note that we chose $2^{\lceil \log_2(d+1) \rceil}$ as the block size to ensure that the size of each block is a power of two. The ordered pair of labels appearing on these two nodes consists of two distinct elements of $\mathcal{X}^{\prime}$, so there are at most $d \cdot (d-1)$ possibilities. Hence, among the $d \cdot (d-1) + 1$ extracted depth-$2$ trees, by the pigeonhole principle, two have the same ordered pair of labels. Taking these two copies and their least common ancestor produces a Level-constrained Littlestone tree of depth $3$.

Iterating the above reasoning, one sees that to construct a Level-constrained Littlestone tree of depth $r + 1$, it suffices to consider the leftmost
\begin{equation*}
    \prod_{i=1}^{r} 2^{\left \lceil \log_2 \! \left( \prod_{j=0}^{i-1}(d-j) + 1 \right) \right \rceil}
\end{equation*}
consecutive nodes at the level $d - 1$ of $\mathcal{T}$. In particular, this extraction is possible whenever $\mathcal{T}$ has at least that many nodes at level $d-1$. Since level $d-1$ of $\mathcal{T}$ contains exactly $2^{d-1}$ nodes, it suffices that
\begin{equation*}
    2^{d-1} \; \geq \; \prod_{i=1}^{r} 2^{\left \lceil \log_2 \! \left( \prod_{j=0}^{i-1}(d-j) + 1 \right) \right \rceil},
\end{equation*}
or equivalently,
\begin{equation*}
    d-1 \; \geq \;
    \mathlarger{\sum_{i=1}^{r}} \left \lceil \log_2 \! \left( \prod_{j=0}^{i-1}(d-j) + 1 \right) \right \rceil.
\end{equation*}

Now, for every $i \in \{1, 2, \ldots, r\}$, we have $\prod_{j=0}^{i-1}(d-j) \leq d^i$, and since $\lceil \log_2(n + 1) \rceil \leq 1 + \log_2 n$ for every $n \in \mathbb{N}$, we get
\begin{equation*}
    \left \lceil \log_2 \! \left( \prod_{j=0}^{i-1}(d-j) + 1 \right) \right \rceil \leq 1 + i \log_2 d.
\end{equation*}
Thus, it is enough to require that
\begin{equation*}
    d-1 \; \geq \; \sum_{i=1}^{r} \bigl(1 + i \log_2 d\bigr) \; = \; r + \frac{r(r+1)}{2} \log_2 d.
\end{equation*}

Let $s := \sqrt{2 (d-1) / \log_2 d}$, and note that $s \geq 1$. We choose $r := \lfloor s \rfloor - 1$, so that $0 \leq r \leq s - 1 < d$ and $r(r+1) \leq s(s-1)$. Moreover, $s - 1 \leq \frac{s}{2} \log_2 d$, since $\log_2 d \geq 2$ for $d \geq 4$, and this is checked directly for $d \in \{2, 3\}$. Hence,
\begin{equation*}
    r + \frac{r(r+1)}{2} \log_2 d \; \leq \; s - 1 + \frac{s(s-1)}{2} \log_2 d \; \leq \; \frac{s^2}{2} \log_2 d \; = \; d - 1,
\end{equation*}
and we obtain $\operatorname{LLD}(\mathcal{C}) \geq r + 1 = \lfloor s \rfloor$, as claimed.

Finally, suppose that $\operatorname{PLD}(\mathcal{C}) = \infty$. Then, for every $d \geq 2$, there exists a Littlestone tree of depth $d$ shattered by $\mathcal{C}$ whose non-leaf nodes are labeled by $d$ points (see the proof of Lemma~\ref{lemma: T-lower-bound}). The above argument uses only such a tree, and hence $\operatorname{LLD}(\mathcal{C}) \geq \lfloor \sqrt{2 (d-1) / \log_2 d} \rfloor$ for every $d \geq 2$. Therefore, $\operatorname{LLD}(\mathcal{C}) = \infty$. This completes the proof.
\end{proof}

Our second result in this section shows that the right inequality of Theorem~\ref{theorem: lld-result} can be strict, with an arbitrarily large gap, although, by the same theorem, the two dimensions are finite for exactly the same concept classes. Formally, we have the following proposition.

\begin{proposition} \label{proposition: pld-lld-gap}
For every $m \in \mathbb{N}$, there exists a concept class $\mathcal{C}_m \subseteq \{0, 1, 2, 3\}^{[m] \times \{a, b, c\}}$ such that $\operatorname{PLD}(\mathcal{C}_m) = 3m$ and $\operatorname{LLD}(\mathcal{C}_m) = 2m$.
\end{proposition}

\begin{proof}
We begin with the case $m = 1$. Let $\mathcal{G} \subseteq \{0, 1, 2, 3\}^{\{a, b, c\}}$ consist of the following eight concepts, where we write each concept $g$ as the triple $(g(a), g(b), g(c))$:
\begin{equation*}
    \mathcal{G} := \big\{ (0,0,0), \, (0,0,1), \, (0,1,2), \, (0,1,3), \, (1,0,0), \, (1,1,0), \, (1,2,1), \, (1,3,1) \big\}.
\end{equation*}
For $u \in \{0, 1\}$, let $\mathcal{G}^{u} := \{ g \in \mathcal{G} \mid g(a) = u \}$.

Let $\mathcal{T}_0$ be the Littlestone tree of depth $3$ that queries $a$ at the root, then $b$ and $c$ below the edge labeled by $0$, and $c$ and $b$ below the edge labeled by $1$. Since $\mathcal{G}^{0}$ splits into two pairs at $b$, each of which splits at $c$, and $\mathcal{G}^{1}$ splits into two pairs at $c$, each of which splits at $b$, the edges of $\mathcal{T}_0$ can be labeled so that the eight concepts of $\mathcal{G}$ witness its shattering. As $\mathcal{T}_0$ uses only the points $a$, $b$, $c$, we get $\operatorname{PLD}(\mathcal{G}) \geq 3$, and thus $\operatorname{PLD}(\mathcal{G}) = 3$ by \autoref{def: pld}.

Next we argue that $\operatorname{LLD}(\mathcal{G}) = 2$. The tree of depth $2$ that queries $a$ and then $b$, with all edges labeled by $0$ and $1$, is a Level-constrained Littlestone tree shattered by $\mathcal{G}$, as witnessed by $(0,0,0)$, $(0,1,2)$, $(1,0,0)$, and $(1,1,0)$. To show an upper bound, note that a shattered tree of depth $k$ requires $2^k$ distinct concepts, one for each root-to-leaf path, since two such paths take different edges where they split. Now suppose that a Level-constrained Littlestone tree of depth $3$ is shattered by $\mathcal{G}$. Its root is not labeled by $b$ or $c$: below each root edge lies a shattered tree of depth $2$ for the concepts taking one value at the root, while no value at $b$ or at $c$ is taken by four concepts of $\mathcal{G}$. Thus, the root is labeled by $a$, and the two subtrees below it are shattered by $\mathcal{G}^{0}$ and $\mathcal{G}^{1}$. Their roots are labeled by a common point, which is $b$ or $c$ since the concepts in each $\mathcal{G}^{u}$ agree at $a$. If it is $b$, then, since the concepts in $\mathcal{G}^{1}$ take four distinct values at $b$, each edge out of the root of the subtree for $\mathcal{G}^{1}$ is consistent with at most one of them, but the tree of depth $1$ below it requires two: a contradiction (and similarly for $c$, with $\mathcal{G}^{0}$ in place of $\mathcal{G}^{1}$). Since a deeper shattered tree could be truncated to depth $3$, it follows that $\operatorname{LLD}(\mathcal{G}) = 2$.

For general $m$, let $\mathcal{X}_m := [m] \times \{a, b, c\}$, and let
\begin{equation*}
    \mathcal{C}_m := \big\{ f \in \{0, 1, 2, 3\}^{\mathcal{X}_m} \;\big|\; f(\ell, \cdot) \in \mathcal{G} \text{ for every } \ell \in [m] \big\}
\end{equation*}
be the product of $m$ copies of $\mathcal{G}$ on the blocks $\{\ell\} \times \{a, b, c\}$, $\ell \in [m]$. Stacking copies of $\mathcal{T}_0$ one block after another, with a copy on block $\ell + 1$ below every leaf of the copies on block $\ell$, gives a Littlestone tree of depth $3m$ on the $3m$ points of $\mathcal{X}_m$, which is shattered by the product class $\mathcal{C}_m$. Thus, $\operatorname{PLD}(\mathcal{C}_m) \geq 3m$, and hence $\operatorname{PLD}(\mathcal{C}_m) = 3m$ by \autoref{def: pld}. Stacking the above Level-constrained Littlestone tree of depth $2$ in the same way gives a Level-constrained Littlestone tree of depth $2m$ shattered by $\mathcal{C}_m$, so $\operatorname{LLD}(\mathcal{C}_m) \geq 2m$.

To show that $\operatorname{LLD}(\mathcal{C}_m) \leq 2m$, let $\mathcal{T}$ be a Level-constrained Littlestone tree of depth $D$ shattered by $\mathcal{C}_m$. Since a shattered tree cannot repeat a point along a root-to-leaf path (a repeated point would need two distinct labels on some path), the levels of $\mathcal{T}$ are labeled by distinct points; thus, $D = \sum_{\ell = 1}^{m} D_\ell$, where $D_\ell$ is the number of levels labeled by points of block $\ell$. Fix $\ell \in [m]$, and replace the subtree rooted at every node labeled by a point outside block $\ell$ with the subtree rooted at its left child. Then, identifying $(\ell, x)$ with $x$, we obtain a Level-constrained Littlestone tree of depth $D_\ell$ shattered by $\mathcal{G}$, since the restriction to block $\ell$ of a concept consistent with a root-to-leaf path of $\mathcal{T}$ is consistent with the corresponding path of the new tree. Hence, $D_\ell \leq \operatorname{LLD}(\mathcal{G}) = 2$, and altogether, $D \leq 2m$. This finishes the proof.
\end{proof}

\begin{remark}
The gap in Proposition~\ref{proposition: pld-lld-gap} also appears in the number of mistakes. For every $\operatorname{T} \geq 3m$, we have $\mathbf{M}^{\star}(\mathcal{C}_m, \operatorname{T}) = 3m$. Indeed, $\mathbf{M}^{\star}(\mathcal{C}_m, \operatorname{T}) \leq \operatorname{LD}(\mathcal{C}_m)$ holds as in the proof of Theorem~\ref{theorem_1}, and $\operatorname{LD}(\mathcal{C}_m) \leq |\mathcal{X}_m| = 3m$, since the instances along a root-to-leaf path of a shattered tree are distinct. Conversely, the adversary can force $3m$ mistakes by following the tree of depth $3m$ from the proof of Proposition~\ref{proposition: pld-lld-gap} as in the proof of Lemma~\ref{lemma: T-lower-bound}, using the remaining $\operatorname{T} - 3m$ rounds to repeat points. In contrast, in the transductive model, where the order of the instances is fixed and revealed in advance, a learner makes at most $2m$ mistakes at every horizon. Indeed, on each block, the learner copies the revealed label on repeated points, and on first appearances it plays an optimal strategy for $\mathcal{G}$ along their fixed order. This makes at most two mistakes per block, since forcing three mistakes on the three points of a block along a fixed order requires a Level-constrained Littlestone tree of depth $3$ shattered by $\mathcal{G}$.
\end{remark}

Our third result in this section shows that, in terms of the minimax number of mistakes, the gap between the adversary-directed model and the transductive model can be quadratic. To this end, we use the binary concept classes of \cite{chaseoptimal}, which are easy in the transductive model. Formally, we have the following proposition.

\begin{proposition} \label{proposition: quadratic-gap}
For every integer $d \geq 43$, let $\mathcal{H}_d \subseteq \{0, 1\}^{\mathcal{X}}$ be the concept class of Theorem~D.1 of \cite{chaseoptimal}, which satisfies $\operatorname{LD}(\mathcal{H}_d) = d$ and whose minimax number of mistakes in the transductive model is $\mathcal{O}(\sqrt{d})$ at every horizon. Then, for $\operatorname{T}_d := 2^d - 1$, we have $\mathbf{M}^{\star}(\mathcal{H}_d, \operatorname{T}_d) = d$.
\end{proposition}

\begin{proof}
The upper bound $\mathbf{M}^{\star}(\mathcal{H}_d, \operatorname{T}_d) \leq \operatorname{LD}(\mathcal{H}_d) = d$ follows from the Standard Optimal Algorithm of \cite{littlestone1988learning}, which makes at most $\operatorname{LD}(\mathcal{H}_d)$ mistakes on any realizable sequence. To show a lower bound, let $\mathcal{T}$ be a Littlestone tree of depth $d$ shattered by $\mathcal{H}_d$, which has exactly $2^d - 1 = \operatorname{T}_d$ non-leaf nodes, and fix a deterministic adversary-directed online learning rule $\mathbf{A}$. Let the adversary first reveal the sequence $\mathrm{S} \in \mathcal{X}^{\operatorname{T}_d}$ of the labels of the non-leaf nodes of $\mathcal{T}$, one entry per node. Then, starting from the root, the adversary follows a root-to-leaf path of $\mathcal{T}$, presenting in each round the entry of the current node and revealing the label of an outgoing edge that differs from the prediction of $\mathbf{A}$; thus, $\mathbf{A}$ errs in each of the first $d$ rounds. Since $\mathcal{T}$ is shattered, some $h \in \mathcal{H}_d$ is consistent with this path, and if the adversary labels the remaining $\operatorname{T}_d - d$ entries of $\mathrm{S}$ by $h$, it follows that the entire sequence is realizable. Since this applies to \emph{any} deterministic rule $\mathbf{A}$, we conclude that $\mathbf{M}^{\star}(\mathcal{H}_d, \operatorname{T}_d) \geq d$. This finishes the proof.
\end{proof}

Thus, at the horizon $\operatorname{T}_d$, allowing the adversary to choose the order adaptively increases the minimax number of mistakes from $\mathcal{O}(\sqrt{d})$ to $d$.

Our fourth result compares the perfect Littlestone dimension with the $\operatorname{DS}$ dimension. Formally, we have the following proposition.

\begin{proposition} \label{proposition: ds-result}
There exists a concept class $\mathcal{C} \subseteq \mathcal{Y}^{\mathcal{X}}$ such that $\operatorname{PLD}(\mathcal{C}) = \infty$ and $\operatorname{DS}(\mathcal{C}) = 1$.
\end{proposition}

\begin{proof}
Note that according to Theorem~\ref{theorem: lld-result}, we always have $\operatorname{PLD}(\mathcal{C}) \geq \operatorname{LLD}(\mathcal{C})$. As a result, Proposition~2 in \cite{hanneke2024multiclass} concludes the proof.
\end{proof}

Our fifth result in this section demonstrates that for every concept class $\mathcal{C} \subseteq \mathcal{Y}^\mathcal{X}$, its perfect Littlestone dimension is always less than or equal to its Littlestone dimension. Furthermore, we show that there exists a concept class $\mathcal{C}^{\prime} \subseteq \mathcal{Y}^\mathcal{X}$ such that $\operatorname{PLD}(\mathcal{C}^{\prime}) = 1$ but $\operatorname{LD}(\mathcal{C}^{\prime}) = \infty$. These two results are shown in Proposition~\ref{proposition: ld-result}.

\begin{proposition} \label{proposition: ld-result}
For every concept class $\mathcal{C} \subseteq \mathcal{Y}^\mathcal{X}$, we have: $\operatorname{PLD}(\mathcal{C}) \leq \operatorname{LD}(\mathcal{C})$. Moreover, there exists a concept class $\mathcal{C}^{\prime} \subseteq \{ 0, 1 \}^\mathcal{X}$ such that $\operatorname{PLD}(\mathcal{C}^{\prime}) = 1$ but $\operatorname{LD}(\mathcal{C}^{\prime}) = \infty$.
\end{proposition}

\begin{proof}
First, we prove that for every concept class $\mathcal{C} \subseteq \mathcal{Y}^\mathcal{X}$, we have: $\operatorname{PLD}(\mathcal{C}) \leq \operatorname{LD}(\mathcal{C})$. To see this, note that the definition of the perfect Littlestone dimension \autoref{def: pld} is more restricted compared to the definition of the Littlestone dimension \autoref{def: ld}. As a result, for every concept class $\mathcal{C} \subseteq \mathcal{Y}^\mathcal{X}$, we have: $\operatorname{PLD}(\mathcal{C}) \leq \operatorname{LD}(\mathcal{C})$.

Next, we show that there exists a concept class $\mathcal{C}^{\prime} \subseteq \{ 0, 1 \}^\mathcal{X}$ such that $\operatorname{PLD}(\mathcal{C}^{\prime}) = 1$ but $\operatorname{LD}(\mathcal{C}^{\prime}) = \infty$. To show this, we consider the concept class of thresholds over the natural numbers. In particular, let $\mathcal{C}^{\prime} = \{ c \; | \; c : \mathbb{N} \rightarrow \{ 0, 1 \}, \; \exists_{r \in \mathbb{N}} \; \forall_{i \in \mathbb{N}, i \leq r} \; c(i) = 0 \; \land \; \forall_{i \in \mathbb{N}, r < i} \; c(i) = 1 \}$. It is well known that $\operatorname{LD}(\mathcal{C}^{\prime}) = \infty$ and $\operatorname{VC}(\mathcal{C}^{\prime}) = 1$. Finally, note that because the label space of $\mathcal{C}^{\prime}$ is $\{ 0, 1 \}$, we have: $\operatorname{PLD}(\mathcal{C}^{\prime}) = \operatorname{VC}(\mathcal{C}^{\prime})$. This finishes the proof.
\end{proof}

Our final result in this section demonstrates that there exists a concept class $\mathcal{C} \subseteq \mathcal{Y}^\mathcal{X}$ such that $\operatorname{G}(\mathcal{C}) = 1$ and $\operatorname{PLD}(\mathcal{C}) = \infty$. Moreover, we show that there exists a concept class $\mathcal{C}^{\prime} \subseteq \mathcal{Y}^\mathcal{X}$ such that $\operatorname{G}(\mathcal{C}^{\prime}) = \infty$ and $\operatorname{PLD}(\mathcal{C}^{\prime}) = 1$. These two results are shown in Proposition \ref{proposition: graph-result}. As a result, the Graph dimension and the perfect Littlestone dimension are generally not comparable. Furthermore, our first claim has an interesting consequence. In particular, it illustrates that having a finite perfect Littlestone dimension is not necessary to have a bounded-size sample compression scheme. This follows from the fact that having a finite Graph dimension is sufficient to have a bounded-size sample compression scheme \cite{david2016supervised}.

\begin{proposition} \label{proposition: graph-result}
There exists a concept class $\mathcal{C} \subseteq \mathcal{Y}^\mathcal{X}$ such that $\operatorname{G}(\mathcal{C}) = 1$ and $\operatorname{PLD}(\mathcal{C}) = \infty$. Moreover, there exists a concept class $\mathcal{C}^{\prime} \subseteq \mathcal{Y}^\mathcal{X}$ such that $\operatorname{G}(\mathcal{C}^{\prime}) = \infty$ and $\operatorname{PLD}(\mathcal{C}^{\prime}) = 1$.
\end{proposition}

\begin{proof}
First, we show that there exists a concept class $\mathcal{C} \subseteq \mathcal{Y}^\mathcal{X}$ such that $\operatorname{G}(\mathcal{C}) = 1$ and $\operatorname{PLD}(\mathcal{C}) = \infty$. To show this, we rely on Proposition~3 in the work of \cite{hanneke2024multiclass}. In particular, they showed that there exists a concept class $\mathcal{C} \subseteq \mathcal{Y}^\mathcal{X}$ such that $\operatorname{G}(\mathcal{C}) = 1$ and $\operatorname{LLD}(\mathcal{C}) = \infty$. Note that based on Theorem~\ref{theorem: lld-result}, we have: $\operatorname{LLD}(\mathcal{C}) \leq \operatorname{PLD}(\mathcal{C})$. As a result, there exists a concept class $\mathcal{C} \subseteq \mathcal{Y}^\mathcal{X}$ such that $\operatorname{G}(\mathcal{C}) = 1$ and $\operatorname{PLD}(\mathcal{C}) = \infty$.

Next, we show that there exists a concept class $\mathcal{C}^{\prime} \subseteq \mathcal{Y}^\mathcal{X}$ such that $\operatorname{G}(\mathcal{C}^{\prime}) = \infty$ and $\operatorname{PLD}(\mathcal{C}^{\prime}) = 1$. To show this, we rely on Example~1 in the work of \cite{hanneke2023multiclass}. In particular, they showed that there exists a concept class $\mathcal{C}^{\prime} \subseteq \mathcal{Y}^\mathcal{X}$ such that $\operatorname{LD}(\mathcal{C}^{\prime}) = 1$, and this class satisfies $\operatorname{G}(\mathcal{C}^{\prime}) = \infty$ \cite{daniely2011multiclass}. Note that based on Proposition~\ref{proposition: ld-result}, we have: $\operatorname{PLD}(\mathcal{C}^{\prime}) \leq \operatorname{LD}(\mathcal{C}^{\prime})$. Moreover, $\operatorname{PLD}(\mathcal{C}^{\prime}) \geq 1$, since $\mathcal{C}^{\prime}$ contains two concepts that disagree at some instance. As a result, there exists a concept class $\mathcal{C}^{\prime} \subseteq \mathcal{Y}^\mathcal{X}$ such that $\operatorname{G}(\mathcal{C}^{\prime}) = \infty$ and $\operatorname{PLD}(\mathcal{C}^{\prime}) = 1$. This finishes the proof.
\end{proof}

%% file: checklist.tex
\section*{NeurIPS Paper Checklist}

\begin{enumerate}

\item {\bf Claims}
    \item[] Question: Do the main claims made in the abstract and introduction accurately reflect the paper's contributions and scope?
    \item[] Answer: \answerYes{} 
    \item[] Justification: All claims made in the abstract and introduction of this paper are supported by detailed proofs.

\item {\bf Limitations}
    \item[] Question: Does the paper discuss the limitations of the work performed by the authors?
    \item[] Answer: \answerYes{} 
    \item[] Justification: The paper clearly states all the assumptions made. In addition, in the Conclusion section, we note that our results characterize the possible rates rather than exact class-dependent values, and we point out future directions. We make no claim about computational efficiency.

\item {\bf Theory assumptions and proofs}
    \item[] Question: For each theoretical result, does the paper provide the full set of assumptions and a complete (and correct) proof?
    \item[] Answer: \answerYes{} 
    \item[] Justification: This paper provides a full set of assumptions and a complete proof for every Theoretical result.

\item {\bf Experimental result reproducibility}
    \item[] Question: Does the paper fully disclose all the information needed to reproduce the main experimental results of the paper to the extent that it affects the main claims and/or conclusions of the paper (regardless of whether the code and data are provided or not)?
    \item[] Answer: \answerNA{} 
    \item[] Justification: The paper does not contain experiments.

\item {\bf Open access to data and code}
    \item[] Question: Does the paper provide open access to the data and code, with sufficient instructions to faithfully reproduce the main experimental results, as described in supplemental material?
    \item[] Answer: \answerNA{} 
    \item[] Justification: The contribution of this work is mainly theoretical, thus there are no experiments requiring data or code.

\item {\bf Experimental setting/details}
    \item[] Question: Does the paper specify all the training and test details (e.g., data splits, hyperparameters, how they were chosen, type of optimizer) necessary to understand the results?
    \item[] Answer: \answerNA{} 
    \item[] Justification: This paper does not include experiments.

\item {\bf Experiment statistical significance}
    \item[] Question: Does the paper report error bars suitably and correctly defined or other appropriate information about the statistical significance of the experiments?
    \item[] Answer: \answerNA{} 
    \item[] Justification: This paper does not include experiments.

\item {\bf Experiments compute resources}
    \item[] Question: For each experiment, does the paper provide sufficient information on the computer resources (type of compute workers, memory, time of execution) needed to reproduce the experiments?
    \item[] Answer: \answerNA{} 
    \item[] Justification: This paper does not include experiments.
    
\item {\bf Code of ethics}
    \item[] Question: Does the research conducted in the paper conform, in every respect, with the NeurIPS Code of Ethics \url{https://neurips.cc/public/EthicsGuidelines}?
    \item[] Answer: \answerYes{} 
    \item[] Justification: The authors have reviewed the NeurIPS Code of Ethics and confirmed that the research conducted in this work conforms to it.

\item {\bf Broader impacts}
    \item[] Question: Does the paper discuss both potential positive societal impacts and negative societal impacts of the work performed?
    \item[] Answer: \answerNA{} 
    \item[] Justification: The research presented in this paper is foundational work in the field of learning theory; we do not anticipate any immediate societal consequences.
    
\item {\bf Safeguards}
    \item[] Question: Does the paper describe safeguards that have been put in place for responsible release of data or models that have a high risk for misuse (e.g., pre-trained language models, image generators, or scraped datasets)?
    \item[] Answer: \answerNA{} 
    \item[] Justification: This paper is theoretical and poses no such risks.

\item {\bf Licenses for existing assets}
    \item[] Question: Are the creators or original owners of assets (e.g., code, data, models), used in the paper, properly credited and are the license and terms of use explicitly mentioned and properly respected?
    \item[] Answer: \answerNA{} 
    \item[] Justification: The paper does not use existing assets.

\item {\bf New assets}
    \item[] Question: Are new assets introduced in the paper well documented and is the documentation provided alongside the assets?
    \item[] Answer: \answerNA{} 
    \item[] Justification: The paper does not introduce or release new assets.

\item {\bf Crowdsourcing and research with human subjects}
    \item[] Question: For crowdsourcing experiments and research with human subjects, does the paper include the full text of instructions given to participants and screenshots, if applicable, as well as details about compensation (if any)? 
    \item[] Answer: \answerNA{} 
    \item[] Justification: The paper does not involve crowdsourcing nor research with human subjects.

\item {\bf Institutional review board (IRB) approvals or equivalent for research with human subjects}
    \item[] Question: Does the paper describe potential risks incurred by study participants, whether such risks were disclosed to the subjects, and whether Institutional Review Board (IRB) approvals (or an equivalent approval/review based on the requirements of your country or institution) were obtained?
    \item[] Answer: \answerNA{} 
    \item[] Justification: The paper does not involve crowdsourcing nor research with human subjects.

\item {\bf Declaration of LLM usage}
    \item[] Question: Does the paper describe the usage of LLMs if it is an important, original, or non-standard component of the core methods in this research? Note that if the LLM is used only for writing, editing, or formatting purposes and does \emph{not} impact the core methodology, scientific rigor, or originality of the research, declaration is not required.
    \item[] Answer: \answerNA{} 
    \item[] Justification: The core method development in this research does not involve LLMs as any important, original, or non-standard components.

\end{enumerate}

%% file: References.bib
@book{cesa2006prediction,
    title={Prediction, Learning, and Games},
    author={Cesa-Bianchi, N. and Lugosi, G.},
    isbn={9781139454827},
    year={2006},
    publisher={Cambridge University Press}
}

@article{robbins1952sequential,
    title={Some Aspects of the Sequential Design of Experiments},
    author={Robbins, Herbert},
    journal={Bulletin of the American Mathematical Society},
    volume={58},
    number={5},
    pages={527--535},
    year={1952}
}

@article{blackwell1956approachability,
    title={An Analog of the Minimax Theorem for Vector Payoffs},
    author={Blackwell, David},
    journal={Pacific Journal of Mathematics},
    volume={6},
    number={1},
    pages={1--8},
    year={1956}
}

@incollection{hannan1957approximation,
    title={Approximation to {B}ayes Risk in Repeated Play},
    author={Hannan, James},
    booktitle={Contributions to the Theory of Games III},
    pages={97--139},
    publisher={Princeton University Press},
    year={1957}
}

@article{rosenblatt1958perceptron,
    title={The Perceptron: A Probabilistic Model for Information Storage and Organization in the Brain},
    author={Rosenblatt, Frank},
    journal={Psychological Review},
    volume={65},
    number={6},
    pages={386--408},
    year={1958}
}

@article{littlestone1988learning,
    title={Learning quickly when irrelevant attributes abound: A new linear-threshold algorithm},
    author={Littlestone, Nick},
    journal={Machine learning},
    volume={2},
    pages={285--318},
    year={1988},
    publisher={Springer}
}

@inproceedings{ben2009agnostic,
    title={Agnostic Online Learning},
    author={Ben-David, Shai and P{\'a}l, D{\'a}vid and Shalev-Shwartz, Shai},
    booktitle={COLT},
    year={2009}
}

@inproceedings{daniely2011multiclass,
    title={Multiclass learnability and the {ERM} principle},
    author={Daniely, Amit and Sabato, Sivan and Ben-David, Shai and Shalev-Shwartz, Shai},
    booktitle={Proceedings of the 24th Annual Conference on Learning Theory},
    pages={207--232},
    year={2011},
    organization={JMLR Workshop and Conference Proceedings}
}

@inproceedings{hanneke2023multiclass,
    title={Multiclass online learning and uniform convergence},
    author={Hanneke, Steve and Moran, Shay and Raman, Vinod and Subedi, Unique and Tewari, Ambuj},
    booktitle={The Thirty Sixth Annual Conference on Learning Theory},
    pages={5682--5696},
    year={2023},
    organization={PMLR}
}

@inproceedings{daniely2013price,
    title={The price of bandit information in multiclass online classification},
    author={Daniely, Amit and Helbertal, Tom},
    booktitle={Conference on Learning Theory},
    pages={93--104},
    year={2013},
    organization={PMLR}
}

@inproceedings{long2017new,
    title={New bounds on the price of bandit feedback for mistake-bounded online multiclass learning},
    author={Long, Philip M},
    booktitle={International Conference on Algorithmic Learning Theory},
    pages={3--10},
    year={2017},
    organization={PMLR}
}

@article{geneson2021note,
    title={A note on the price of bandit feedback for mistake-bounded online learning},
    author={Geneson, Jesse},
    journal={Theoretical Computer Science},
    volume={874},
    pages={42--45},
    year={2021},
    publisher={Elsevier}
}

@inproceedings{raman2023multiclass,
    title={Multiclass Online Learnability under Bandit Feedback}, 
    author={Ananth Raman and Vinod Raman and Unique Subedi and Idan Mehalel and Ambuj Tewari},
    booktitle={Proceedings of the 35th International Conference on Algorithmic Learning Theory},
    pages={997--1012},
    year={2024}
}

@inproceedings{10.5555/3737916.3742034,
    author = {Filmus, Yuval and Hanneke, Steve and Mehalel, Idan and Moran, Shay},
    title = {Bandit-feedback online multiclass classification: variants and tradeoffs},
    year = {2024},
    isbn = {9798331314385},
    publisher = {Curran Associates Inc.},
    address = {Red Hook, NY, USA},
    booktitle = {Proceedings of the 38th International Conference on Neural Information Processing Systems},
    articleno = {4118},
    numpages = {35},
    location = {Vancouver, BC, Canada},
    series = {NIPS '24}
}

@inproceedings{hanneke2024for,
    title={For Universal Multiclass Online Learning, Bandit Feedback and Full Supervision are Equivalent},
    author={Steve Hanneke and Amirreza Shaeiri and Hongao Wang},
    booktitle={36th International Conference on Algorithmic Learning Theory},
    year={2025}
}

@inproceedings{hanneke2025nonuniform,
    title={Non-Uniform Multiclass Learning with Bandit Feedback},
    author={Hanneke, Steve and Shaeiri, Amirreza and Wang, Hongao},
    booktitle={The Thirty-ninth Annual Conference on Neural Information Processing Systems},
    year={2025}
}

@inproceedings{abernethy2008optimal,
    title={Optimal Strategies and Minimax Lower Bounds for Online Convex Games},
    author={Jacob D. Abernethy and Peter L. Bartlett and Alexander Rakhlin and Ambuj Tewari},
    booktitle={Annual Conference on Learning Theory},
    year={2008}
}

@article{rakhlin2010online,
    title={Online learning: Random averages, combinatorial parameters, and learnability},
    author={Rakhlin, Alexander and Sridharan, Karthik and Tewari, Ambuj},
    journal={Advances in Neural Information Processing Systems},
    volume={23},
    year={2010}
}

@inproceedings{rakhlin2014online,
    title={Online non-parametric regression},
    author={Rakhlin, Alexander and Sridharan, Karthik},
    booktitle={Conference on Learning Theory},
    pages={1232--1264},
    year={2014},
    organization={PMLR}
}

@article{rakhlin2015online,
    title={Online learning via sequential complexities.},
    author={Rakhlin, Alexander and Sridharan, Karthik and Tewari, Ambuj},
    journal={J. Mach. Learn. Res.},
    volume={16},
    number={1},
    pages={155--186},
    year={2015}
}

@article{rakhlin2015sequential,
    title={Sequential complexities and uniform martingale laws of large numbers},
    author={Rakhlin, Alexander and Sridharan, Karthik and Tewari, Ambuj},
    journal={Probability theory and related fields},
    volume={161},
    pages={111--153},
    year={2015},
    publisher={Springer}
}

@article{rakhlin2017empirical,
    title={Empirical Entropy, Minimax Regret and Minimax Risk},
    author={Alexander Rakhlin and Karthik Sridharan and Alexandre B. Tsybakov},
    journal={Bernoulli},
    volume={23},
    number={2},
    pages={789--824},
    year={2017}
}

@inproceedings{daskalakis2022fast,
    title={Fast rates for nonparametric online learning: from realizability to learning in games},
    author={Daskalakis, Constantinos and Golowich, Noah},
    booktitle={Proceedings of the 54th Annual ACM SIGACT Symposium on Theory of Computing},
    pages={846--859},
    year={2022}
}

@article{attias2023optimal,
    title={Optimal Learners for Realizable Regression: {PAC} Learning and Online Learning},
    author={Attias, Idan and Hanneke, Steve and Kalavasis, Alkis and Karbasi, Amin and Velegkas, Grigoris},
    journal={Advances in Neural Information Processing Systems},
    volume={36},
    year={2023}
}

@inproceedings{raman2024online,
    title={Online Infinite-Dimensional Regression: Learning Linear Operators}, 
    author={Unique Subedi and Vinod Raman and Ambuj Tewari},
    booktitle={Proceedings of the 35th International Conference on Algorithmic Learning Theory},
    pages={1113--1133},
    year={2024}
}

@article{DBLP:journals/siamcomp/GoldmanRS93,
    author       = {Sally A. Goldman and
                  Ronald L. Rivest and
                  Robert E. Schapire},
    title        = {Learning Binary Relations and Total Orders},
    journal      = {{SIAM} J. Comput.},
    volume       = {22},
    number       = {5},
    pages        = {1006--1034},
    year         = {1993},
    doi          = {10.1137/0222062},
    bibsource    = {dblp computer science bibliography, https://dblp.org}
}

@article{DBLP:journals/ml/GoldmanS94,
    author       = {Sally A. Goldman and
                  Robert H. Sloan},
    title        = {The Power of Self-Directed Learning},
    journal      = {Mach. Learn.},
    volume       = {14},
    number       = {1},
    pages        = {271--294},
    year         = {1994},
    doi          = {10.1023/A:1022605628675},
    bibsource    = {dblp computer science bibliography, https://dblp.org}
}

@inproceedings{DBLP:conf/colt/Ben-DavidEK95,
    author       = {Shai Ben{-}David and
                  Nadav Eiron and
                  Eyal Kushilevitz},
    editor       = {Wolfgang Maass},
    title        = {On Self-Directed Learning},
    booktitle    = {Proceedings of the Eighth Annual Conference on Computational Learning
                  Theory, {COLT} 1995, Santa Cruz, California, USA, July 5-8, 1995},
    pages        = {136--143},
    publisher    = {{ACM}},
    year         = {1995},
    doi          = {10.1145/225298.225314},
    bibsource    = {dblp computer science bibliography, https://dblp.org}
}

@article{ben1997online,
    title={Online learning versus offline learning},
    author={Ben-David, Shai and Kushilevitz, Eyal and Mansour, Yishay},
    journal={Machine Learning},
    volume={29},
    pages={45--63},
    year={1997},
    publisher={Springer}
}

@article{DBLP:journals/ml/Ben-DavidE98,
    author       = {Shai Ben{-}David and
                  Nadav Eiron},
    title        = {Self-Directed Learning and Its Relation to the {VC}-Dimension and to
                  Teacher-Directed Learning},
    journal      = {Mach. Learn.},
    volume       = {33},
    number       = {1},
    pages        = {87--104},
    year         = {1998},
    doi          = {10.1023/A:1007510732151},
    bibsource    = {dblp computer science bibliography, https://dblp.org}
}

@inproceedings{DBLP:conf/alt/DevulapalliH24,
    author       = {Pramith Devulapalli and
                  Steve Hanneke},
    editor       = {Claire Vernade and
                  Daniel Hsu},
    title        = {The Dimension of Self-Directed Learning},
    booktitle    = {International Conference on Algorithmic Learning Theory, 25-28 February
                  2024, La Jolla, California, {USA}},
    series       = {Proceedings of Machine Learning Research},
    volume       = {237},
    pages        = {544--573},
    publisher    = {{PMLR}},
    year         = {2024},
    bibsource    = {dblp computer science bibliography, https://dblp.org}
}

@article{hanneke2024trichotomy,
  title={A Trichotomy for Transductive Online Learning},
  author={Hanneke, Steve and Moran, Shay and Shafer, Jonathan},
  journal={Advances in Neural Information Processing Systems},
  volume={36},
  year={2023}
}

@inproceedings{hanneke2024multiclass,
    title={Multiclass Transductive Online Learning},
    author={Steve Hanneke and Vinod Raman and Amirreza Shaeiri and Unique Subedi},
    booktitle={The Thirty-eighth Annual Conference on Neural Information Processing Systems},
    year={2024}
}

@inproceedings{hanneke2025a,
    title={A Trichotomy for List Transductive Online Learning},
    author={Steve Hanneke and Amirreza Shaeiri},
    booktitle={Forty-second International Conference on Machine Learning},
    year={2025}
}

@inproceedings{chaseoptimal,
    title={Optimal Mistake Bounds for Transductive Online Learning},
    author={Chase, Zachary and Hanneke, Steve and Moran, Shay and Shafer, Jonathan},
    booktitle={The Thirty-ninth Annual Conference on Neural Information Processing Systems},
    year={2025}
}

@misc{raman2025transductivelearningaugmentedonlineregression,
    title={Transductive and Learning-Augmented Online Regression}, 
    author={Vinod Raman and Shenghao Xie and Samson Zhou},
    year={2025},
    eprint={2510.03917},
    archivePrefix={arXiv},
    primaryClass={cs.LG}
}

@inproceedings{Diakonikolas2023SelfDirectedLC,
    title={Self-Directed Linear Classification},
    author={Ilias Diakonikolas and Vasilis Kontonis and Christos Tzamos and Nikos Zarifis},
    booktitle={Annual Conference on Learning Theory},
    year={2023}
}

@article{kontonis2024gain,
    title={The Gain from Ordering in Online Learning},
    author={Kontonis, Vasilis and Ma, Mingchen and Tzamos, Christos},
    journal={Advances in Neural Information Processing Systems},
    volume={36},
    year={2023}
}

@article{sokolov2024self,
    title={Self-Directed Learning of Convex Labelings on Graphs},
    author={Sokolov, Georgy and Thiessen, Maximilian and Akhmejanova, Margarita and Vitale, Fabio and Orabona, Francesco},
    journal={arXiv preprint arXiv:2409.01428},
    year={2024}
}

@inproceedings{bousquet2021theory,
    title={A theory of universal learning},
    author={Bousquet, Olivier and Hanneke, Steve and Moran, Shay and Van Handel, Ramon and Yehudayoff, Amir},
    booktitle={Proceedings of the 53rd Annual ACM SIGACT Symposium on Theory of Computing},
    pages={532--541},
    year={2021}
}

@inproceedings{alon2019private,
    title={Private {PAC} learning implies finite {L}ittlestone dimension},
    author={Alon, Noga and Livni, Roi and Malliaris, Maryanthe and Moran, Shay},
    booktitle={Proceedings of the 51st Annual ACM SIGACT Symposium on Theory of Computing},
    pages={852--860},
    year={2019}
}

@inproceedings{bun2020equivalence,
    title={An equivalence between private classification and online prediction},
    author={Bun, Mark and Livni, Roi and Moran, Shay},
    booktitle={2020 IEEE 61st Annual Symposium on Foundations of Computer Science (FOCS)},
    pages={389--402},
    year={2020},
    organization={IEEE}
}

@article{alon2022private,
    title={Private and online learnability are equivalent},
    author={Alon, Noga and Bun, Mark and Livni, Roi and Malliaris, Maryanthe and Moran, Shay},
    journal={Journal of the ACM (JACM)},
    volume={69},
    number={4},
    pages={1--34},
    year={2022},
    publisher={ACM New York, NY}
}

@article{rakhlin2013optimization,
    title={Optimization, learning, and games with predictable sequences},
    author={Rakhlin, Sasha and Sridharan, Karthik},
    journal={Advances in Neural Information Processing Systems},
    volume={26},
    year={2013}
}

@article{syrgkanis2015fast,
    title={Fast convergence of regularized learning in games},
    author={Syrgkanis, Vasilis and Agarwal, Alekh and Luo, Haipeng and Schapire, Robert E},
    journal={Advances in Neural Information Processing Systems},
    volume={28},
    year={2015}
}

@incollection{natarajan1988two,
    title={Two new frameworks for learning},
    author={Natarajan, Balas K and Tadepalli, Prasad},
    booktitle={Machine Learning Proceedings 1988},
    pages={402--415},
    year={1988},
    publisher={Elsevier}
}

@article{natarajan1989learning,
    title={On learning sets and functions},
    author={Natarajan, Balas K},
    journal={Machine Learning},
    volume={4},
    pages={67--97},
    year={1989},
    publisher={Springer}
}

@inproceedings{ben1992characterizations,
    title={Characterizations of learnability for classes of $\{0, \ldots, n\}$-valued functions},
    author={Ben-David, Shai and Cesa-Bianchi, Nicolo and Long, Philip M},
    booktitle={Proceedings of the fifth annual workshop on Computational learning theory},
    pages={333--340},
    year={1992}
}

@article{haussler1995generalization,
  title={A generalization of {S}auer's lemma},
  author={Haussler, David and Long, Philip M},
  journal={Journal of Combinatorial Theory, Series A},
  volume={71},
  number={2},
  pages={219--240},
  year={1995},
  publisher={Elsevier}
}

@article{rubinstein2006shifting,
  title={Shifting, one-inclusion mistake bounds and tight multiclass expected risk bounds},
  author={Rubinstein, Benjamin and Bartlett, Peter and Rubinstein, J},
  journal={Advances in Neural Information Processing Systems},
  volume={19},
  year={2006}
}

@article{daniely2012multiclass,
  title={Multiclass learning approaches: A theoretical comparison with implications},
  author={Daniely, Amit and Sabato, Sivan and Shalev-Shwartz, Shai},
  journal={Advances in Neural Information Processing Systems},
  volume={25},
  year={2012}
}

@inproceedings{daniely2014optimal,
    title={Optimal learners for multiclass problems},
    author={Daniely, Amit and Shalev-Shwartz, Shai},
    booktitle={Conference on Learning Theory},
    pages={287--316},
    year={2014},
    organization={PMLR}
}

@article{brukhim2021multiclass,
    title={Multiclass boosting and the cost of weak learning},
    author={Brukhim, Nataly and Hazan, Elad and Moran, Shay and Mukherjee, Indraneel and Schapire, Robert E},
    journal={Advances in Neural Information Processing Systems},
    volume={34},
    pages={3057--3067},
    year={2021}
}

@inproceedings{brukhim2022characterization,
    title={A Characterization of Multiclass Learnability}, 
    author={Nataly Brukhim and Daniel Carmon and Irit Dinur and Shay Moran and Amir Yehudayoff},
    booktitle={2022 IEEE 63rd Annual Symposium on Foundations of Computer Science (FOCS)},
    pages={943--955},
    year={2022}
}

@article{david2016supervised,
    title={Supervised learning through the lens of compression},
    author={David, Ofir and Moran, Shay and Yehudayoff, Amir},
    journal={Advances in Neural Information Processing Systems},
    volume={29},
    year={2016}
}

@misc{cohen2025samplecomplexityagnosticmulticlass,
    title={Sample Complexity of Agnostic Multiclass Classification: Natarajan Dimension Strikes Back}, 
    author={Alon Cohen and Liad Erez and Steve Hanneke and Tomer Koren and Yishay Mansour and Shay Moran and Qian Zhang},
    year={2025},
    eprint={2511.12659},
    archivePrefix={arXiv},
    primaryClass={cs.LG}
}
